\documentclass{article}
\PassOptionsToPackage{dvipsnames,table}{xcolor}
\usepackage[margin=1in]{geometry}
\usepackage[T1]{fontenc}
\usepackage{lmodern}

\usepackage[numbers]{natbib}

\usepackage{amsmath,amsfonts,bm}

\def\1{\bm{1}}

\DeclareMathAlphabet{\mathsfit}{\encodingdefault}{\sfdefault}{m}{sl}
\SetMathAlphabet{\mathsfit}{bold}{\encodingdefault}{\sfdefault}{bx}{n}

\DeclareMathOperator*{\argmax}{arg\,max}
\DeclareMathOperator*{\argmin}{arg\,min}

\usepackage{authblk}
\usepackage{adjustbox}
\usepackage{booktabs}
\usepackage{wrapfig}
\usepackage{graphicx}
\usepackage{float}
\usepackage{xcolor}
\usepackage{booktabs}
\usepackage{tabularx}
\usepackage{array}
\usepackage{pifont}
\usepackage{xspace}
\usepackage{wrapfig}
\usepackage{enumitem}
\usepackage{bbm}
\usepackage{algorithm}
\usepackage{algpseudocode}
\usepackage{amsmath}
\usepackage{multirow}
\usepackage{longtable}
\usepackage{subcaption}
\usepackage{tikz}
\usepackage{pifont}
\usepackage{etoolbox}
\usepackage{hyperref}
\usepackage{url}
\date{}

\newcommand\CrispyDrug{\emph{CrispyDrug}\xspace}
\newcommand{\cmark}{\textcolor{ForestGreen}{\ding{51}}} 
\newcommand{\xmark}{\textcolor{BrickRed}{\ding{55}}} 
\newcommand{\ind}{\perp\!\!\!\!\perp}

\newcommand*\circledgreen[1]{
\tikz[baseline=(char.base)]{
  \node[shape=circle, draw=ForestGreen!60, fill=ForestGreen!10, thick, inner sep=1pt] (char) {\scriptsize\textsf{#1}};
}}

\newcommand*\circledblue[1]{
\tikz[baseline=(char.base)]{
  \node[shape=circle, draw=NavyBlue!60, fill=NavyBlue!10, thick, inner sep=1pt] (char) {\scriptsize\textsf{#1}};
}}

\title{CrispyDrug: A Causal Framework for Learning Shared Representations of Genetic and Chemical Perturbations}

\author[1,2,3]{Frederic Saab}
\author[4,5]{Valentyn Melnychuk}
\author[4,5]{Jonas Schweisthal}
\author[4,5]{Stefan Feuerriegel}
\author[1,2,3,6,7]{Dieter Saur}

\affil[1]{Institute for Translational Cancer Research (TranslaTUM), School of Medicine and Health, TU Munich, Munich, Germany} 
\affil[2]{Division of Translational Cancer Research, German Cancer Research Center (DKFZ) and German Cancer Consortium (DKTK), Heidelberg, Germany}
\affil[3]{Institute of Experimental Cancer Therapy, School of Medicine and Health, TU Munich, Munich, Germany}
\affil[4]{Munich Center for Machine Learning, Munich, Germany}
\affil[5]{LMU, Munich, Germany}
\affil[6]{German Cancer Consortium (DKTK), German Cancer Research Center (DKFZ), Heidelberg, Germany}
\affil[7]{Department of Medicine II, TUM University Hospital, TU Munich, Munich, Germany}

\begin{document}

\maketitle
\begin{abstract}
    Large-scale single-cell RNA-seq perturbation datasets provide detailed measurements of how interventions alter cellular state. However, existing perturbation models typically focus on either genetic or chemical perturbations, while causal methods for jointly modeling both perturbation types are missing. Here, we introduce CrispyDrug, a novel causal framework for learning joint representations of genetic and chemical perturbations from single-cell transcriptomic data. CrispyDrug treats both perturbation types as interventions on a shared cellular outcome and learns representations through their effects on post-treatment gene expression. Our framework proceeds in two stages. 
    (1) First, it learns perturbation representations by predicting post-treatment expression and, at the same time, balances the representations wrt. to the perturbation type. (2) Second, it trains perturbation-type-specific decoders that map the joint representations back to genetic or chemical perturbations. Across large-scale experiments in the K562 leukemia cell line, we find that CrispyDrug captures heterogeneous transcriptional responses and achieves stronger predictive performance than existing perturbation models. By analyzing the learned latent space and cross-perturbation retrieval, we further find that the joint representation links genetic and chemical perturbations through similarities in their transcriptional effects. To the best of our knowledge, CrispyDrug is the first framework to jointly model both genetic and chemical perturbations in single-cell transcriptomics with an explicit causal interpretation.
\end{abstract}

\section{Introduction}

\begin{wrapfigure}{r}{0.35\textwidth}
    \vspace{-1.4cm}
    \centering
    \includegraphics[width=\linewidth]{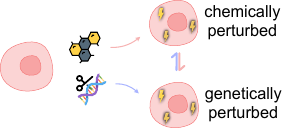}
    \vspace{-0.6cm}
    \caption{Cell lines perturbed by either a chemical or a genetic perturbagen, and their gene expression has been sequenced ~post-treatment.}
    \vspace{-0.2cm}
    \label{fig:general}
\end{wrapfigure}

Single-cell perturbation transcriptomics measures how cellular state changes in response to controlled interventions \citep[e.g.,][]{peidliScPerturbHarmonizedSinglecell2024, heumosPertpyEndtoendFramework2026, dimitrovInterpretationExtrapolationPerturbation2026c}: (i)~\emph{genetic perturbations}, such as CRISPR-based gene perturbations, or (ii)~\textit{chemical perturbations}, such as small-molecule treatments (see Figure~\ref{fig:general}). Single-cell RNA-sequencing (scRNA-seq) is then performed post-treatment. Here, {\emph{we aim to jointly learn representations of genetic and chemical perturbations to predict their effects on post-treatment gene expression measured by scRNA-seq}.

Existing methods for this task typically model \textbf{\underline{either}} genetic perturbations \textbf{\underline{or}} chemical perturbations (see Section~\ref{sec:related_work}).\footnote{For extensive literature overviews, see \citet{peidliScPerturbHarmonizedSinglecell2024, heumosPertpyEndtoendFramework2026, dimitrovInterpretationExtrapolationPerturbation2026c}.} For example, state-of-the-art methods such as GEARS  \citep{roohaniPredictingTranscriptionalOutcomes2024b} focuses on genetic perturbations, whereas chemCPA, PRnet, and GraphVCI \citep{lotfollahiPredictingCellularResponses2023b, qiPredictingTranscriptionalResponses2024a,wuPredictingCellularResponses2025} primarily model chemical perturbations. Closest to our setting are BioLORD and CPA \citep{piranDisentanglementSinglecellData2024b,hetzelPredictingCellularResponses2022}, which can be applied across both perturbation types, but do \textbf{not} jointly learn a shared representation from genetic and chemical perturbations. However, \emph{jointly} modeling both perturbation types is desirable in practice for several reasons: (1)~\textbf{knowledge sharing}, the response patterns learned from one perturbation type can inform the other through the common measured cellular outcome of both perturbation types (post-treatment gene expression); (2)~\textbf{inverse therapeutic queries} such as identifying compounds that approximate the cellular effects of targeting gene X in cell type Y (i.e, target-to-drug), thereby offering an efficient way of designing therapies; (3)~\textbf{target validation}, by guiding researchers about the potential context-dependent effect of perturbations \citep{lambConnectivityMapUsing2006,krill-burgerPartialGeneSuppression2023,moffatImpactCRISPRCancer2024}.

A key challenge is that perturbation-response prediction is inherently a \emph{causal inference} problem. In causal terminology \citep{rubin1974estimating,rosenbaum1983central,imbens2015causal}, genetic and chemical perturbations are interventions, the post-treatment gene expression is the outcome, and the causal target is the cellular state that would result under a given intervention. However, because scRNA-seq requires cell lysis, each cell is observed under only one treatment condition; responses to alternative interventions therefore are unobserved and remain counterfactual. Surprisingly, despite the causal structure of the task, existing perturbation models  \citep[e.g.,][]{roohaniPredictingTranscriptionalOutcomes2024b,hetzelPredictingCellularResponses2022,lotfollahiPredictingCellularResponses2023b, qiPredictingTranscriptionalResponses2024a} are formulated primarily as predictive or associational learning problems and do \textbf{not} allow for a causal interpretation to their predictions. To this end, a \emph{causal machine learning} framework for multi-perturbation type analysis is missing.

To address this gap, \textbf{we introduce \CrispyDrug, a \underline{causal} framework for learning \underline{joint} representations of genetic and chemical perturbations from single-cell transcriptomic data on a common cell line.} \CrispyDrug treats genetic and chemical perturbations as different interventions to learn a joint representation that predicts the causal effect on cellular outcomes. A non-trivial challenge is that the two perturbation types are defined in different treatment spaces, such that a shared representation should be aligned by similarity in the \emph{causal effects} rather than by similarity between the perturbagens themselves. To do so, our \CrispyDrug framework consists of two stages: \circledblue{1}~Perturbation-type-specific encoders map genetic and chemical perturbagens into a shared latent space; the representation is learned to be both (i)~predictive of cellular outcomes and (ii)~non-predictive of the perturbation type to promote outcome prediction \emph{and} cross-perturbation generalization. \circledblue{2}~Perturbation-type-specific decoders map the learned representations back to the corresponding genetic or chemical perturbation space, thus allowing for rigorous causal interpretation.

Our \textbf{main contributions} are three-fold:\footnote{Code is available via an anonymized {Git repository} (\url{https://anonymous.4open.science/r/crispydrug_iclr-B11F/}). Upon acceptance, we will move the code to a public GitHub.}
\begin{description}[leftmargin=*, labelsep=0.5em]
\item[\circledgreen{1}] We introduce \CrispyDrug, which is, to the best of our knowledge, the first representation learning framework for jointly estimating the causal effect of both genetic and chemical perturbations. 
\item[\circledgreen{2}] We provide an explicit causal formulation based on potential outcomes, where we establish identification at both the perturbation and representation levels, and assign the causal interpretation to interventions in the representation space through natural soft interventions.
\item[\circledgreen{3}] Using large-scale perturbation datasets of the (1) K562 leukemia cell line as well as (2) multiple cell lines including K562, we show that the predictive performance of our \CrispyDrug outperforms existing baselines and that the learned joint representations capture biologically meaningful structure for cross-perturbation insights.  

\end{description}

\vspace{-0.2cm}
\section{Related work}
\label{sec:related_work}
\vspace{-0.2cm}

\begin{wraptable}{r}{0.3\textwidth}
    \vspace{-1.5cm}
    \centering
    \caption{Comparison of key methods for single-cell perturbation modeling.}
    \vspace{0.1cm}
    \setlength{\tabcolsep}{3pt}
    \renewcommand{\arraystretch}{1.1}
    \scalebox{0.69}{
    \begin{tabular}{@{}llccc@{}}
        \toprule
        &Method & Chemical & Genetic & Joint \\
        \cmidrule(lr){2-5}
        &GEARS \citep{roohaniPredictingTranscriptionalOutcomes2024b}            & \xmark & \cmark & \xmark\\
        &CPA \citep{hetzelPredictingCellularResponses2022}             & \xmark & \cmark & \xmark \\
        \cmidrule(lr){2-5}
        &PRnet \citep{qiPredictingTranscriptionalResponses2024a}           & \cmark & \xmark & \xmark\\
        &GraphVCI \citep{wuPredictingCellularResponses2025}        & \cmark & \xmark & \xmark \\
        &chemCPA \citep{lotfollahiPredictingCellularResponses2023b}         & \cmark & \xmark & \xmark\\
        \cmidrule(lr){2-5}
        &Biolord \citep{piranDisentanglementSinglecellData2024b}          & \cmark & \cmark & \xmark\\
        \cmidrule(lr){2-5}
        &\textbf{\CrispyDrug (ours)} & \cmark & \cmark & \cmark\\
        \bottomrule 
    \end{tabular}}
    \centering
    \vspace{-0.2cm}
    \label{tab:comparisonmethods}
\end{wraptable}

\textbf{Single-cell perturbation modeling.} Single-cell perturbation modeling aims to predict how cellular gene expressions change in response to a genetic or chemical intervention. Recent approaches have focused on modeling genetic and chemical perturbations \emph{separately} (see Table~\ref{tab:comparisonmethods}). $\bullet$\,For \emph{genetic} perturbations, \textbf{GEARS} \citep{roohaniPredictingTranscriptionalOutcomes2024b} uses prior knowledge to embed the perturbed and unperturbed states; and \textbf{CPA} combines disentanglement and contrastive learning \citep{hetzelPredictingCellularResponses2022}. $\bullet$\,For \emph{chemical} perturbations, \textbf{chemCPA} relies on disentanglement and contrastive learning to train a perturbation and covariate discriminator \citep{lotfollahiPredictingCellularResponses2023b}; \textbf{GraphVCI} refines a gene relation graph \citep{kamimotoDissectingCellIdentity2023} and uses covariate and treatment to predict gene expression post perturbation; \textbf{PRnet} utilizes DMSO/control-treated cells as input, which provides a learnable perturbation embedding built from the perturbagen molecule and dose to then predict post-perturbation expression \citep{wuPredictingCellularResponses2025,qiPredictingTranscriptionalResponses2024a}; and \textbf{BioLord} \citep{piranDisentanglementSinglecellData2024b} learns disentangled representations that can be used across perturbations and cellular contexts. $\Rightarrow$ \emph{However, these methods treat perturbation modeling as a prediction problem within a specific treatment space. Consequently, genetic and chemical perturbations are typically modeled \textbf{separately} and not represented within a common space. In contrast, we learn a \textbf{joint} representation to promote knowledge sharing.}

\textbf{Joint representation learning across perturbation types.} Given the richness of information that each perturbation type can deliver, this motivates an approach that focuses on this. Moreover, recently, works have incorporated both perturbation types through foundation models \citep{adduriPredictingCellularResponses2026,tajOmniPertDeepLearning2025}, which seek to generalize across perturbation types and biological contexts. Nevertheless, foundation models tend to optimize at the cost of the richness of each perturbation type, and they do not address coupling chemical and genetic perturbations. Unipert \citep{liUniPertG2CPBridgesGenetic2026a}, which was published as we write this article, is the only method that addresses the coupling of genetic and chemical perturbations. They do so by using graph-based, contrastive objectives and database annotations to achieve a common space on which the perturbagens would be represented, namely, protein space. Unipert pairs perturbagens of different types independently of cellular outcome, thus ignoring the potential for perturbagen $\times$ cell type interactions. $\Rightarrow$ \emph{However, methods from this stream do \textbf{not} utilize perturbation transcriptomics. More importantly, existing works do \textbf{not} provide an explicit causal interpretation
of the learned perturbation representations and, as we show later, do not address the
\textbf{multiple-versions-of-treatment} problem \citep{vanderweele2013causal} induced by mapping distinct perturbations to the same representation.}

\textbf{Causal modeling of cellular perturbations.} 
Perturbation transcriptomics is inherently a causal inference problem, where the perturbations act as controlled interventions, and the resulting molecular measurements quantify the effect on the cellular state \citep{dimitrovInterpretationExtrapolationPerturbation2026c}. Yet, most perturbation models discussed above are formulated primarily as predictive or associative models \citep{hetzelPredictingCellularResponses2022,qiPredictingTranscriptionalResponses2024a, roohaniPredictingTranscriptionalOutcomes2024b, lotfollahiPredictingCellularResponses2023b}, \emph{without} an explicit causal estimand or causal identification strategy. Again, as we will show later, by ignoring causal identification, a many-to-one treatment representation can induce a
\emph{multiple-versions-of-treatment} problem.

Existing causal approaches in scRNA address two different causal tasks. (1)~\textbf{Causal discovery} methods \citep{rohbeck24aBicycleIntervention,kamimotoDissectingCellIdentity2023,wenApplyingCausalDiscovery2023} aim to recover the regulatory graph from observational, interventional, or temporal data. However, their primary output is a \textit{regulatory graph} but \textbf{not} the \textit{causal effect} of a perturbation. (2)~\textbf{Counterfactual attribution} methods \citep{dongCausalIdentificationSinglecell2023b,bunneLearningSinglecellPerturbation2023b} address a \emph{counterfactual} problem by coupling control and perturbed cellular populations to infer how a specific cell observed under one treatment would have behaved under another. In Pearl's causal hierarchy \citep{pearl2009causality,bareinboim2022pearl}, this is a layer-three \textit{counterfactual} query (i.e., \emph{what would have happened under an alternative treatment?}) but \textbf{not} a layer-two \textit{interventional} question of estimating treatment effects on cellular outcomes (i.e., $\operatorname{do}(T=t)$; i.e., \emph{what happens to the cellular outcome if we intervene and set the treatment to $t$}?). $\Rightarrow$ \emph{However, despite the interventional nature of perturbation transcriptomics, explicit treatment effect modeling at the interventional level --- particularly jointly across genetic and chemical perturbations --- is underexplored.}

\textbf{Reserach gap.} Despite the inherently interventional nature of perturbation transcriptomics, there is \underline{no} method for jointly modeling genetic and chemical perturbations wrt. their treatment effects.

\vspace{-0.2cm}
\section{Causal framework for learning joint representations} \label{sec:assumptions}
\vspace{-0.2cm}

In the following, we introduce our causal framework for the prediction of the potential gene expressions after cell perturbations and motivate \CrispyDrug from a theoretical perspective.

\textbf{Input.} We consider a fused experimental dataset $\mathcal{D}_N = \{(x_i, s_i, t_i, y_i)\}_{i=1}^N$ sampled i.i.d. from a (mixture) distribution $\mathbb{P}(S, X, T, Y)$ where $N$ is the dataset size. The dataset is `fused' in the sense that it contains data from two types of perturbations (i.e., genetic and chemical). The corresponding mixture distribution $\mathbb{P}(X, S, T, Y)$ merges two perturbations types and has the following variables:

$\bullet$\, $X \in \mathcal{X} \subseteq \mathbb{R}^{d_x}$ are \emph{pre-treatment covariates}. In our case, those are average expressions of the unexposed cells (namely, cells under a baseline condition) from the same parent cell line. As we will see later, using such baseline covariates as $X$ is compatible with our causal assumptions. Specifically, the average expressions of the unexposed cells are computed from separately sequenced, unexposed cells and are thus neither affected by nor involved in the assignment of perturbations. \\
$\bullet$\, $S \in \mathcal{S} =\{\mathrm{g}, \mathrm{c}\}$ is a random \emph{perturbation type}: $\mathrm{g}$ is a genetic perturbation, and $\mathrm{c}$ is a chemical perturbation, respectively. \\
$\bullet$\, $T \in \mathcal{T} = \{\mathrm{c}\}\times \mathcal{T}_\mathrm{c} \cup \{\mathrm{g}\}\times \mathcal{T}_\mathrm{g}$ is a \emph{perturbation (treatment) variable} that depends on the perturbation type. Here, for $S = \mathrm{g}$ genetic perturbations, $\mathcal{T}_\mathrm{g} = \mathcal{A}_\mathrm{g} \times \mathcal{D}_\mathrm{g}$ is a \emph{bundle genetic treatment space} consisting of a genetic embedding, $A \in \mathcal{A}_\mathrm{g}$, and a binary dosage indicator, $D \in \mathcal{D}_\mathrm{g} = \{0, 1\}$. At the same time, for $S = \mathrm{c}$ chemical perturbations, $\mathcal{T}_\mathrm{c} = \mathcal{A}_\mathrm{c} \times \mathcal{D}_\mathrm{c}$ is a \emph{bundle chemical treatment space} consisting of a chemical embedding  $A \in \mathcal{A}_\mathrm{c}$, and a continuous dosage on a log-scale, $D \in \mathcal{D}_\mathrm{c} \in \mathbb{R}^+$. For both perturbation type, the control is represented as zero (i.e., $(0, 0) \in \mathcal{T}_{s}$ for $s\in \{\mathrm{g}, \mathrm{c}\}$). \\
$\bullet$\, $Y \in \mathbb{R}^{d_y}$ is an outcome, i.e., a $d_y$-dimensional gene expression after a perturbation $T$ of type $S$.

Prediction modeling often focuses on predicting the expression profiles of treated cells \citep{roohaniPredictingTranscriptionalOutcomes2024b, hetzelPredictingCellularResponses2022,wuPredictingCellularResponses2025,qiPredictingTranscriptionalResponses2024a}. These approaches typically model only a single perturbation type (at a time). However, our method, apart from predicting gene expression, also incorporates multiple perturbation types and uses causal language to characterize the relationship between interventions and outcomes, thereby providing a causal interpretation of the learned representations.

\textbf{Causal prediction target.} In our work, we adopt the \emph{potential outcomes framework} \citep{rubin1974estimating} to formalize the causal task and thus ensure a causal interpretation. We denote by $Y[s,t]$ the potential gene-expression outcome that would be observed under perturbation $t$ of type $s$. For a cell exposed to the observed perturbation $(S, T) = (s,t)$, $Y[s,t]$ coincides with the \emph{factual} outcome $Y$, whereas the outcomes $Y[s',t']$ under alternative perturbations $(s',t') \neq (s,t)$ are \emph{counterfactual} and are therefore not jointly observed for the same cell (see Figure~\ref{fig:causal} (a) for an illustration).

We aim to learn a \emph{low-dimensional representation of both perturbation types} $R_s(t): \mathcal{T}_s \to  \mathcal{R} \subseteq \mathbb{R}^{d_r}$, such that it satisfies the following two conditions. That is, it should be (1)~predictive of the potential gene expression $Y[s, t]$ after a perturbation $t$ of type $s$ (which is called a \emph{hard intervention}, where the perturbation type and treatment are externally fixed to $(s,t)$ rather than generated according to their observational assignment mechanism) and (2)~represented in a shared latent space where it is agnostic to the perturbation type $S$ (we therefore refer to the representation space as \emph{joint} across genetic and chemical perturbations). Both properties are as follows:

\begin{itemize}[leftmargin=0.5cm,itemsep=-0.55mm]
    \item[\textbf{(a)}] For the fixed representation $r = R_s(t)$, the conditional distribution of the potential gene expression at the representation level (i.e., $\mathbb{P}(Y[r] \mid X =x)$) should be as close as possible to the analogous distribution in the original high-dimensional treatment space (i.e., $\mathbb{P}(Y[s, t] \mid X =x)$): 
    \begingroup\makeatletter\def\f@size{9}\check@mathfonts
    \begin{equation} \label{eq:pred-target}
        \mathbb{P}(Y[r] \mid X =x) \approx \mathbb{P}(Y[s, t] \mid X =x) \text{ for } r = R_s(t), \text{ where } t \in \mathcal{T}.
    \end{equation}
    \endgroup
    \item[\textbf{(b)}] Then, the random representation $R_S(T)$ should be independent of the perturbation type $S$:  
    \begingroup\makeatletter\def\f@size{9}\check@mathfonts
    \begin{equation}
        S \ind R_S(T).
    \end{equation}
    \endgroup
    Enforcing this independence property is also called a \emph{balancing constraint} for representations $R_S(T)$ \citep{johansson2016learning,ganin2016domain}.
\end{itemize}

\begin{figure}[t]
    \vspace{-0.3cm}
    \centering
    \includegraphics[width=\textwidth]{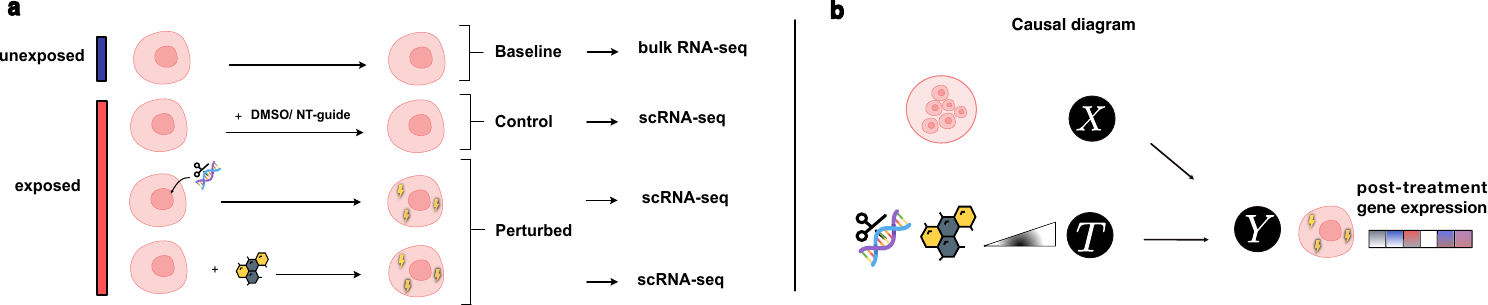}
    \vspace{-0.6cm}
    \caption{\textbf{A causal view on scRNA perturbations}. \textbf{(a)}~The destructive nature of scRNA sequencing \citep{chiDolorisDualConditional2026, dongCausalIdentificationSinglecell2023b} precludes observing the same cell's response under more than one intervention assignment. Moreover, it also prevents measuring exposed cells' individual pre-treatment expressions. Consequently, cells derived from a clone of a common parent cell line are assigned to separate samples that are either left unexposed (= baseline condition); exposed to dimethyl sulfoxide (DMSO) in the case of chemical perturbations or non-targeting guides in the case of genetic perturbations (= the control); or exposed to a genetic/chemical perturbagen. Importantly, we use the averaged expression (also known as bulk RNA-seq) of the unexposed cells as a proxy for the unobservable pre-treatment cell expression $X$. 
    \textbf{(b)}~A causal diagram that characterizes the fused experimental data and motivates our \CrispyDrug.}
    \label{fig:causal}
    \vspace{-0.3cm}
\end{figure}

\textbf{Causal assumptions.} In order to identify both potential distributions of gene expressions (i.e., $\mathbb{P}(Y[r] \mid X =x)$ and $\mathbb{P}(Y[s, t] \mid X =x)$) from the observed data distribution $\mathbb{P}(X, S, T, Y)$, we rely on the following standard assumptions for causal inference \citep{rubin1974estimating,rosenbaum1983central,imbens2015causal}. (i)~\textbf{\textit{Consistency}}: If a cell is exposed to the treatment $T = t$ of type $S = s$, its potential gene expression coincides with the observed one: $Y = Y[s, t]$. (ii)~\textbf{\textit{Overlap}}: the probability of receiving any treatment is bounded away from zero: $\mathbb{P}(T=t, S=s\mid X=x) > 0$. (iii)~\textbf{\textit{Full randomization}}: Treatment assignment is fully randomized (i.e., the data is experimental): $(S, T) \ind (Y[s,t], X)$ for every $s \in \mathcal{S}$ and $t \in \mathcal{T}$.\footnote{Notably, the randomization within each experiment alone does not guarantee full randomization of the fused dataset. For this, cross-study exchangeability must additionally hold. Specifically, (iii)~\emph{full randomization} is equivalent to the conjunction of (iii-i)~\emph{within-study randomization}, $T \ind (Y[s,t],X)\mid S$, and (iii-ii)~\emph{cross-study exchangeability}, $S \ind (Y[s,t],X)$.} Under these assumptions, both potential outcome distributions from Eq.~\eqref{eq:pred-target} are identified. Also, the assumptions (a)--(c) are naturally satisfied in cell experiments and correspond to the causal diagram in Figure ~\ref{fig:causal}. 

\textbf{High-dimensional treatment effects.} 
The distribution of the potential gene expression in the original treatment space is as follows:
\begingroup\makeatletter\def\f@size{9}\check@mathfonts
\begin{equation} \label{eq:full-id}
    \mathbb{P}(Y[s, t] \mid X = x) \overset{\text{Ass.\,(iii)}}{=} \mathbb{P}(Y[s, t] \mid X = x, T=t, S=s) \overset{\text{Ass.\,(i)}}{=} \mathbb{P}(Y \mid X = x, T=t, S = s),
\end{equation}
\endgroup
and Ass.~(ii)~overlap ensures that the latter conditional distribution is well-defined. Yet, learning the right-hand side of Eq.~\eqref{eq:full-id} poses a big challenge, given that both $Y$ and $T$ can be high-dimensional. Hence, our main goal is to learn low-dimensional representations of treatments $R_s(t)$ with a proper causal interpretation.

\textbf{Representation-level effects \& multiple-versions-of-treatment problem.} The representation-level potential gene expressions, on the other hand, require slightly more attention. Since $R_s(\cdot)$ is a deterministic and, in general, many-to-one transformation from the original high-dimensional perturbation space into a low-dimensional representation space, \emph{\textbf{setting $R$ to $r$ does not uniquely determine an original perturbation $t$}}. We therefore interpret $Y[r]$ as the potential outcome under some \emph{soft intervention}\footnote{Unlike hard interventions, that apply the same genetic or chemical perturbation to every cell; soft interventions, in our setting, assign cells a distribution over perturbations that map to the same representation $r$.} $\pi_r(s,t)$ \citep{munoz2012population,vanderweele2013causal}, namely, a probability distribution supported on the set $\mathcal{G}(r):=\{(s,t) \in \mathcal{S} \times \mathcal{T}: R_s(t)=r\}$ (= pre-image of $R_s$). Then, under the assumptions (a)--(c), the conditional distribution of $Y[r]$ is identified as
\begingroup\makeatletter\def\f@size{9}\check@mathfonts
\begin{gather}
    \begin{split}\label{eq:repr-id}
        \mathbb{P}(Y[r]\mid X=x) &\overset{\text{def.}}{=} \sum_{(s,t)\in\mathcal{G}(r)} \mathbb{P}(Y[s,t] \mid S=s,T=t,X=x) \, \pi_r(s,t) \\
        &\overset{\text{Ass.\,(iii),(i)}}{=} \sum_{(s,t)\in\mathcal{G}(r)} \mathbb{P}(Y \mid S=s,T=t,X=x) \, \pi_r(s,t).
    \end{split}
\end{gather}
\endgroup
We immediately see that different choices of $\pi_r$ generally lead to different potential distributions of gene expressions,\footnote{Unless the representation $R_s(t)$ is invertible, or the right-hand side of Eq.~\eqref{eq:repr-id} is invariant wrt. $\pi_r$.} $\mathbb{P}(Y[r]\mid X=x)$, even when the representation $R_s(t)$ is kept fixed. It turns out, one particular choice of the soft intervention that is based on the observed data distribution $P(S, T, R_S(T))$, namely, $\pi_r(s, t) = \mathbb{P}(S=s,T=t\mid R=r)$, yields a much simpler identification formula:
\begingroup\makeatletter\def\f@size{9}\check@mathfonts
\begin{align} \label{eq:repr-id-simpler}
    \mathbb{P}(Y[r] \mid X=x) & \overset{\text{Eq.~\eqref{eq:repr-id}}}{=} \sum_{(s,t)\in\mathcal{G}(r)} \mathbb{P}(Y \mid S=s,T=t,X=x) \, \mathbb{P}(S=s,T=t\mid R=r) \\
    & \overset{\text{Ass.\,(iii)}}{=} \sum_{(s,t)\in\mathcal{G}(r)} \mathbb{P}(Y \mid S=s,T=t,X=x, R=r) \, \mathbb{P}(S=s,T=t\mid R=r, X=x) \nonumber \\
    & = \mathbb{P}(Y\mid R=r,X=x), \nonumber
\end{align}
\endgroup
where the last equality holds by the law of total probability.
Therefore, we call this soft intervention \textbf{\emph{natural}} and, from now on, we use it as our \emph{main causal interpretation} of the representation-level potential gene expression $Y[r]$. Informally, the natural soft intervention $r$ corresponds to a mixture over all genetic and chemical perturbations that map to the same representation $r$, weighted according to their prevalence in the observed perturbation distribution. 

\textbf{How to learn a representation with desired properties?} So far, we have shown how an \emph{arbitrary} representation $r =R_s(t)$ can be assigned a causal interpretation from the observed data. However, our initial goal was to learn a representation that is \textbf{(a)}~predictive of the potential outcomes $Y[s,t]$ and \textbf{(b)}~agnostic to a perturbation type $S$. Luckily, both \textbf{(a)} and \textbf{(b)} can be achieved within our causal framework. For example, Eq.~\eqref{eq:repr-id-simpler} suggests a direct strategy for \textbf{(a)}: Since $\mathbb{P}(Y[r]\mid X=x)=\mathbb{P}(Y\mid R=r,X=x)=\mathbb{P}(Y\mid R=R_s(t),X=x)$, we can learn an ideal representation $R_s^*(t)$ together with an outcome model $P^*(y\mid r,x)$ that estimates the ground truth $\mathbb{P}(Y[r] \mid X=x)$ by \emph{jointly maximizing the log-likelihood} of the observed gene expression $Y$:
\begingroup\makeatletter\def\f@size{9}\check@mathfonts
\begin{equation} \label{eq:risk-prediction}
    P^*, R_s^* = \argmax_{P, R_s} \mathbb{E}\big [\log P(Y \mid R_S(T), X)\big].
\end{equation}
\endgroup
At the same time, to achieve \textbf{(b)}~the independence wrt. the perturbation type, we can minimize some distributional distance $\operatorname{dist}\{\cdot;\cdot\}$ between the representations of the genetic perturbations, $\mathbb{P}(R_S \mid S = \mathrm{g})$, and the representations of the chemical distributions, $\mathbb{P}(R_S \mid S = \mathrm{g})$. Thus, a perfectly balanced representation $R_s^*(t)$ would minimize the following risk:
\begingroup\makeatletter\def\f@size{9}\check@mathfonts
\begin{equation} \label{eq:risk-balancing}
    R_s^* = \argmin_{R_s} \mathbb{E}\big [\operatorname{dist}\big\{\mathbb{P}(R_S(T) \mid S = \mathrm{g}) ; \mathbb{P}(R_S(T) \mid S = \mathrm{c}) \big\} \big].
\end{equation}
\endgroup
Therefore, enforcing both properties \textbf{(a)} and \textbf{(b)} requires combining both risks in Eq.~\eqref{eq:risk-prediction}-\eqref{eq:risk-balancing}.

\textbf{Motivation of our \CrispyDrug.} Our causal framework naturally motivates a two-stage architecture. In \emph{Stage}~\circledblue{1}, we learn the representation $R_s(t)$ to be simultaneously \textbf{(a)}~predictive of post-perturbation gene expression and \textbf{(b)}~balanced across perturbation types, \emph{directly operationalizing} Eq.~\eqref{eq:risk-prediction}-\eqref{eq:risk-balancing}. In \emph{Stage}~\circledblue{2}, we fix the learned joint representations; and, by using perturbation-type-specific probabilistic decoders, we recover the underlying \emph{natural soft interventions} mechanism, $\mathbb{P}(S, T \mid R =r)$. Both stages thus enable cross-perturbation-type learning of perturbations with similar transcriptional effects.

\vspace{-0.2cm}
\section{CrispyDrug: Neural instantiation of the causal framework} \label{sec:gen_inst}
\vspace{-0.2cm}

\textbf{Overview.} \CrispyDrug proceeds in two stages (see Figure~\ref{fig:architecture}). In \textbf{Stage}~\protect\circledblue{1}, perturbation-type-specific encoders map genetic and chemical perturbagens into a common latent space. These representations are learned such that they are simultaneously predictive of post-perturbation gene expression and balanced across perturbation types, thereby encouraging perturbations with similar cellular effects to be represented similarly. In \textbf{Stage}~\protect\circledblue{2}, the Stage~\protect\circledblue{1} encoders are frozen, and the learned perturbation representations are used as fixed inputs to perturbation-type-specific decoders, which reconstruct the corresponding genetic or chemical perturbagen embeddings. We provide pseudocode in Algorithm ~\ref{alg:crispydrug} in the appendix.

\begin{figure}[t]
    \vspace{-0.3cm}
    \centering
    \includegraphics[width=0.8\textwidth]{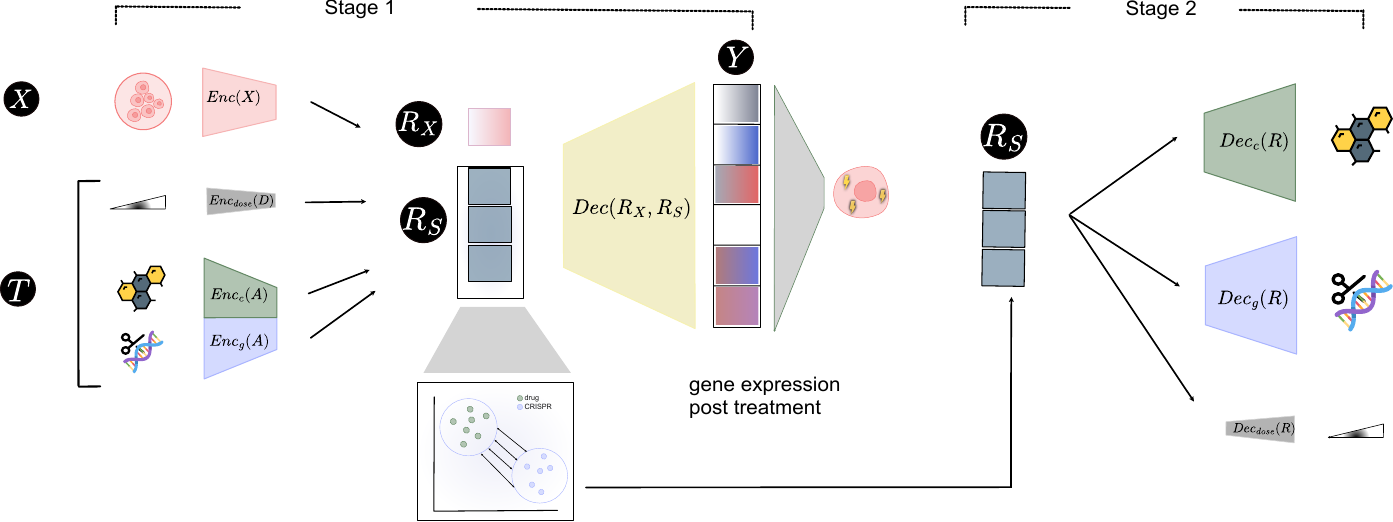}
    \vspace{-0.3cm}
    \caption[\CrispyDrug architecture]{
    \textbf{\CrispyDrug architecture.}
    Stage~\protect\circledblue{1}: We encode cell-line bulk transcriptomics and the perturbagen to predict post-perturbation gene expression, while aligning genetic and chemical perturbation representations.
    Stage~\protect\circledblue{2}: We freeze the representations and use perturbation-type-specific decoders to reconstruct the respective gene or molecule embedding from the learned representation.
    }
    \label{fig:architecture}
    \vspace{-0.3cm}
\end{figure}

\vspace{-0.1cm}
\subsection[Stage 1: Perturbed expression prediction]{Stage~\protect{\circledblue{1}}: Perturbed expression prediction}
\vspace{-0.1cm}

The goal of Stage~\protect\circledblue{1} is to learn a perturbation representation $R_S$ that satisfies the two properties introduced in Sec. ~\ref{sec:assumptions}: it should be \textbf{(a)} \textit{predictive} of the post-perturbation cellular outcome while being \textbf{(b)} \textit{independent} of the perturbation type. To achieve this, we jointly encode the perturbation and the cellular covariates, predict the post-perturbation gene-expression distribution, and regularize the perturbation representations to align across genetic and chemical interventions.

\textbf{How to model the multidimensional outcome $Y$.} To predict the distribution of multidimensional post-perturbation expression profiles, we first define the observed outcome $Y$ as the vector of gene-expression counts measured by scRNA-seq after applying perturbation $T$ of type $S$ to cells with covariates $X$. Given that the observed outcomes are single-cell gene expression counts, we model the corresponding conditional distribution using a zero-inflated negative binomial (ZINB) distribution \citep{gayosoPythonLibraryProbabilistic2022,lopezDeepGenerativeModeling2018}: 
\begin{equation} \label{eq:zinb}
    Y \sim \mathbb{P}(Y \mid X=x, T=t, S=s) = \text{ZINB}(\mu, \theta, z \mid  X=x, T=t, S=s),
\end{equation}
where $\mu, \theta, z$ are the parameters of the conditional ZINB distribution. Here, $\mu$ is the expected negative binomial mean, $\theta$ is the log dispersion parameter and $z$ are the dropout logits. 

\textbf{Encoding perturbations and cellular covariates.} To learn the parameters of the conditional ZINB distribution, we use (i)~a treatment encoder, (ii)~a covariate encoder, and (iii)~a decoder as follows: (i)~The treatment is represented by the perturbagen embedding $A$ and its dose $D$, while $S\in{\mathrm{g},\mathrm{c}}$ indicates whether the perturbation is genetic or chemical. Hence, the treatment encoder outputs the representation 
\begin{equation}
R_S \in \mathbb{R}^{d_r}:= R_S(T) = \operatorname{Enc}_S(A) + \operatorname{Enc}_{\text{dose}}(D)
\end{equation}
where $\operatorname{Enc}_S$ denotes a perturbation-type-specific encoder, with separate parameter sets for genetic and chemical perturbations. (ii)~The covariate encoder maps the pre-treatment covariates $X$ into the same-dimensional latent space:
\begin{equation}
 R_X \in \mathbb{R}^{d_r}: = R_X(X) = \operatorname{Enc}(X), 
\end{equation}
(iii)~Then, the decoder concatenates the representation of covariates $R_X$ and the representation of a perturbagen $R_S$ and predicts the parameters of the conditional ZINB distribution:
\begin{equation}
    \hat{\mu}, \hat{\theta}, \hat{z} := \operatorname{Dec}(R_X, R_S). 
\end{equation}

\textbf{Learning the representations.}~To train two encoders and the decoder, we jointly minimize a composite loss that consists of four components. The first three objectives encourage $R_S$ to retain information that is \textit{predictive} of the cellular response, while the fourth encourages $R_S$ to be \textit{independent} of the perturbation type by aligning the genetic and chemical representation distributions.

\textbf{(1)}~First, to properly learn conditional distributions, we minimize the negative log-likelihood loss wrt. the ground-truth samples $Y$, namely
\begin{equation} \label{eq:nll}
    \mathcal{L}_{\text{ZINB}} = - \frac{1}{N} \sum^N_{i=1} \log [ P(y_i  ; \hat{\mu}_i, \hat{\theta}_i, \hat{z}_i)],
\end{equation}
where \(P(\cdot)\) is the probability mass function of the ZINB distribution (whose explicit formulation is provided in Appendix~\ref{app:loss-zinb}) and \(\hat{\mu}_i\) is the predicted mean of the negative binomial distribution, \(\hat{\theta}_i\) is the predicted dispersion parameter, \(\hat{z}_i\) is the predicted probability of an excess zero.

\textbf{(2)}~To increase the quality of the average predictions, we also compute a normalized mean squared error (nMSE) loss between the predicted gene expressions and the observed mean gene expression profiles:
\begin{equation}
    \mathcal{L}_{\text{nMSE}} = 
    \frac{\sum_{j=1}^{d_y}([\hat{\bar{\mu}}]_j - [\bar{\mu}]_j)^2}{\sum_{j=1}^{d_y}([\bar{\mu}]_j - \sum_{j=1}^{d_y}[\bar{\mu}]_j)^2},
    \label{eq:rseloss}
\end{equation}
where $[\cdot]_j$ is a $j$-th coordinate of the vector, $\hat{\bar{\mu}} = 1/N \, \sum_{i=1}^N \hat{\mu}_i$ and $\bar{\mu} = 1/N \, \sum_{i=1}^N y_i$ are the average predicted and observed gene expressions, respectively.

\textbf{(3)}~In addition to the biological response, the observed count distribution depends on library size, i.e., the total number of observed counts, reads, or unique molecular identifiers (UMIs) assigned to an individual cell. Library size primarily reflects sequencing depth and capture efficiency rather than the biological effect of the perturbation, but it determines the scale at which the expression signal is observed \citep{gayosoPythonLibraryProbabilistic2022, lopezDeepGenerativeModeling2018}. We therefore use both $R_X$ and $R_S$ to predict the library size. For this, we introduce an auxiliary loss based on the Huber loss (see Appendix~\ref{app:loss-huber}): 
\begin{equation}
    \mathcal{L}_{\text{library}} =\operatorname{HuberLoss}(\text{library}_{\text{pred}}, \text{library}_{\text{target}}).
    \label{eq:huberloss}
\end{equation}

\textbf{(4)}~To make the representations of the treatment $R_S$ independent of the perturbation types, we adopt an idea from balancing representations \citep{johansson2016learning} and enforce a Wasserstein distance:
\begin{equation} \label{eq:repdist}
    \mathcal{L}_{\text{bal}} = \hat{W}^2\big\{\mathbb{P}(R_S \mid S = \mathrm{g}) ; \mathbb{P}(R_S \mid S = \mathrm{c})\big\},
\end{equation}
where $\hat{W}^2$ is the empirical Wasserstein distance. 
Minimizing this loss discourages the representation from encoding perturbation type and promotes alignment between the genetic and chemical latent distributions.

\textbf{Combined Stage~\circledblue{1} loss:} Together, the components \textbf{(1)}--\textbf{(3)} are responsible for \textbf{(a)}~making the representations $R_S$ predictive of post-perturbation gene expression; while \textbf{(4)}~makes the same representation \textbf{(b)}~independent of the perturbation type (see Sec.~\ref{sec:assumptions}). We then optimize the combined loss 
\begin{equation}
    \mathcal{L}_{\text{total}} = \mathcal{L}_{\text{ZINB}} + \gamma \cdot \mathcal{L}_{\text{nMSE}} + \omega \cdot \mathcal{L}_{\text{bal}} + \Omega \cdot  \mathcal{L}_{\text{library}},
    \label{eq:totalloss}
\end{equation}
where $\gamma \ge 0$ ,  $\omega \ge 0$ and $\Omega \ge 0$ are the coefficients of corresponding losses from above. 
At the end of Stage~\protect\circledblue{1}, the perturbation encoders therefore provide a shared, outcome-informed representation $R_S$ for \textbf{both} genetic and chemical interventions. 

By jointly optimizing the predictive and balancing objectives, Stage~\protect\circledblue{1} directly operationalizes the causal framework introduced in {Sec.~\ref{sec:assumptions}}. Then, to recover the underlying natural soft interventions (and, thus, causal interpretations) from learned representations $R_S$, we proceed with the following.

\vspace{-0.1cm}
\subsection[Stage 2: Perturbagen reconstruction]{Stage~\protect{\circledblue{2}}: Perturbagen reconstruction} 
\vspace{-0.1cm}

In Stage~\protect\circledblue{2}, we keep the perturbation encoders fixed and use these learned representations to map perturbations back into their original modality-specific embedding spaces. This allows us to examine how perturbations represented through similar cellular effects relate across genetic and chemical treatment spaces.

\textbf{Perturbation-type-specific reconstruction.} We train two perturbation-type-specific decoders and one dosage decoder that reconstruct the corresponding perturbagen embedding:
\begin{equation}
\widehat{A}_g = \operatorname{Dec}_g(R), \qquad \widehat{A}_c = \operatorname{Dec}_c(R), \qquad \widehat{D} = \operatorname{Dec}_{\text{dose}}(R),
\label{eq:representation_decoders}
\end{equation}
where $\operatorname{Dec}_g$ maps the shared representation back to the genetic perturbation space and $\operatorname{Dec}_c$ maps it back to the chemical perturbation space. In this way, the decoders immediately allow for modelling a natural soft intervention, defined in Eq.~\eqref{eq:repr-id-simpler}, via a conditional normal distribution:
\begin{equation}
    \hat{\pi}_r(S, T) = \hat{\mathbb{P}}(S,T\mid R) = N(\operatorname{Dec}_S(R); \sigma^2=1).
\end{equation}

\textbf{Cross-perturbation knowledge sharing.} Once trained, both decoders can be applied to the representation obtained from either a genetic or a chemical perturbation. For example, a representation obtained from a genetic perturbation can be decoded into the chemical embedding space, and vice versa. The reconstructed embedding can then be compared with perturbagens in the respective treatment space, allowing information learned from one perturbation type to be transferred to the other.

\textbf{Interpreting the shared representation.} Stage~\circledblue{2} therefore provides an operational way to examine whether perturbations with similar representations (and, hence, similar predicted cellular effects) have meaningful structure across treatment spaces. If genetic and chemical perturbations with similar representations are mapped to corresponding perturbagens across the two treatment spaces, this suggests that the shared representation captures cross-perturbation structure associated with their predicted cellular responses. 

\textbf{Reconstruction objective.}
To train the perturbation-type-specific decoders and the dosage decoders, we minimize the sum of the following two reconstruction errors: 
\begin{equation}
    \mathcal{L}_{\text{rec}}
    = \mathcal{L}_{\text{pert}} + \lambda_d \, \mathcal{L}_{\text{dose}} =
    \frac{1}{N}\sum_{i=1}^{N}
    \lvert|
    A_i-\widehat{A}_{S_i}
    \rvert|^2_2 + \lambda_d \, \frac{1}{N}\sum_{i=1}^{N}
    \lvert|
    D_i-\widehat{D}_i
    \rvert|^2_2,
\end{equation}
where $\lvert| \cdot \lvert|_2$ is an $L_2$ norm. Each decoder is optimized only using the corresponding perturbation types/dosages, while the Stage~\protect\circledblue{1} encoders remain fixed.

\vspace{-0.2cm}
\section{Experiments}\label{sec:exp}
\vspace{-0.2cm}

\begin{wraptable}{r}{0.6\textwidth}
    \centering
    \vspace{-0.4cm}
    \caption{\textbf{K562 datasets results}, mean $\pm$ standard error over 5 random seeds for all models after hyperparameter tuning. Reported: mean absolute error (MAE), mean squared error (MSE), $R^2$-score, and Pearson correlation ($r$). Results in the table are divided between those from drug models, genetic models and joint models based on the heldout set evaluated on and perturbation type(s) trained on. CrispyDrug$_c$ and CrispyDrug$_g$ denote CrispyDrug trained on either \textbf{only} chemical data or only genetic data, respectively.}
    \vspace{0.1cm}
    \label{tab:bck_k562_hvg: perpert}
    \small
    \setlength{\tabcolsep}{5pt}
    \renewcommand{\arraystretch}{1.1}
    \scalebox{0.55}{
    \begin{tabular}{lccccc}
    \toprule
    \multicolumn{5}{l}{\textbf{K562 cell line:  2 datasets: 1 Chemical~\citep{srivatsanMassivelyMultiplexChemical2020}, 1 Genetic~\citep{replogleMappingInformationrichGenotypephenotype2022}}} \\
    \midrule
    \multicolumn{5}{l}{\textbf{Chemical models}} \\
    \midrule
    \textbf{Method} & $\mathrm{MAE}$ ($\downarrow$) & $\mathrm{MSE}$ ($\downarrow$) & $R^2$ ($\uparrow$) & $r$ ($\uparrow$) & $\rho$ ($\uparrow$) \\
    \midrule
    Perturb Mean & \underline{0.0320 $\pm$ 0.0000} & \underline{0.0057 $\pm$ 0.0000} & \underline{0.9267 $\pm$ 0.0000} & \underline{0.9876 $\pm$ 0.0000} & \underline{0.9845 $\pm$ 0.0000}\\
    Linear & \textbf{0.0313 $\pm$ 0.0000} & \textbf{0.0056 $\pm$ 0.0000} & \textbf{0.9293 $\pm$ 0.0000} & \textbf{0.9883 $\pm$ 0.0000} & \textbf{0.9849 $\pm$ 0.0000} \\
    Biolord & \textit{0.0380 $\pm$ 0.0001} & \textit{0.0079 $\pm$ 0.0001} & \textit{0.8976 $\pm$ 0.0015} & 0.9845 $\pm$ 0.0004 & 0.9816 $\pm$ 0.0004 \\
    ChemCPA & 0.1793 $\pm$ 0.0000 & 0.0958 $\pm$ 0.0000 & -0.4128 $\pm$ 0.0000 & 0.0068 $\pm$ 0.0000 & 0.0301 $\pm$ 0.0000 \\
    PRnet & 0.0717 $\pm$ 0.0002 & 0.0353 $\pm$ 0.0001 & 0.1716 $\pm$ 0.0031 & 0.4833 $\pm$ 0.0047 & 0.8216 $\pm$ 0.0023 \\
    CrispyDrug$_c$  & 0.0424 $\pm$ 0.0014 & 0.0094 $\pm$ 0.0004 & 0.8775 $\pm$ 0.0056 & \textit{0.9855 $\pm$ 0.0004} & \textit{0.9826 $\pm$ 0.0003}\\
    CrispyDrug & 0.0502 $\pm$ 0.0022 & 0.0132 $\pm$ 0.0008 & 0.8296 $\pm$ 0.0108 & 0.9854 $\pm$ 0.0004 & 0.9821 $\pm$ 0.0005\\
    \midrule
    \multicolumn{5}{l}{\textbf{Genetic models}} \\
    \midrule
    \textbf{Method} & $\mathrm{MAE}$ ($\downarrow$) & $\mathrm{MSE}$($\downarrow$) & $R^2$ ($\uparrow$) & $r$ ($\uparrow$) & $\rho$ ($\uparrow$) \\
    \midrule
    Perturb Mean & \underline{0.0729 $\pm$ 0.0000} & \underline{0.0962 $\pm$ 0.0000} & \underline{0.9986 $\pm$ 0.0000} & \underline{0.9998 $\pm$ 0.0000} & \underline{0.9775 $\pm$ 0.0000}\\
    Linear & \textbf{0.0488 $\pm$ 0.0000} & \textbf{0.0405 $\pm$ 0.0000} & \textbf{0.9994 $\pm$ 0.0000} & \textbf{0.9999 $\pm$ 0.0000} & \textbf{0.9893 $\pm$ 0.0000}\\
    CPA & 1.4056 $\pm$ 0.0004 & 66.6028 $\pm$ 0.0062 & 0.0002 $\pm$ 0.0001 & 0.0166 $\pm$ 0.0045 & 0.0048 $\pm$ 0.0090\\
    GEARS & 0.1069 $\pm$ 0.0015 & 0.1962 $\pm$ 0.0207 & 0.9971 $\pm$ 0.0003 & 0.9996 $\pm$ 0.0000 & 0.9498 $\pm$ 0.0007\\
    CrispyDrug$_g$ & \textit{0.0767 $\pm$ 0.0021} & \textit{0.1251 $\pm$ 0.0218} & \textit{0.9982 $\pm$ 0.0003} & \textit{0.9998 $\pm$ 0.0000} & \textit{0.9762 $\pm$ 0.0003}  \\
    CrispyDrug & 0.0960 $\pm$ 0.0062 & 0.4108 $\pm$ 0.0920 & 0.9940 $\pm$ 0.0014 & 0.9997 $\pm$ 0.0000 & 0.9753 $\pm$ 0.0005\\    
    \midrule
    \multicolumn{5}{l}{\textbf{joint models}} \\
    \midrule
    \textbf{Method} & $\mathrm{MAE}$ ($\downarrow$) & $\mathrm{MSE}$ ($\downarrow$) & $R^2$ ($\uparrow$) & $r$ ($\uparrow$) & $\rho$ ($\uparrow$) \\
    \midrule
    Perturb Mean & \underline{0.4787 $\pm$ 0.0000} & \underline{12.8612 $\pm$ 0.0000} & \textit{-63.9321 $\pm$ 0.0000} & \underline{0.8391 $\pm$ 0.0000} & \underline{0.8019 $\pm$ 0.0000}\\
    Linear & \textit{0.5843 $\pm$ 0.0000} & \textit{19.9894 $\pm$ 0.0000} & \underline{-52.4515 $\pm$ 0.0000} & \textit{0.6258 $\pm$ 0.0000} & \textit{0.6643 $\pm$ 0.0000}\\
    CrispyDrug & \textbf{0.0883 $\pm$ 0.0054} & \textbf{0.3446 $\pm$ 0.0767} & \textbf{0.9666 $\pm$ 0.0021} & \textbf{0.9974 $\pm$ 0.0001} & \textbf{0.9765 $\pm$ 0.0005}\\
    \bottomrule
    \end{tabular}}
    \vspace{-0.5cm}
\end{wraptable}

\textbf{Setup.} We evaluate both stages of \CrispyDrug. For Stage~\protect\circledblue{1}, we evaluate how accurately the model predicts post-perturbation gene expression for held-out perturbations on one cell line and, hence, we use the baseline expression ($X$) for only that cell line.
For Stage~\protect\circledblue{2}, we (i) analyze the learned joint representation space and (ii) perform cross-perturbation retrieval between genetic and chemical perturbations. To test for the generalization to useen perturbations for the same cell line, we test on an equal number of held-out perturbations per dataset and across methods.

\textbf{Baselines}. For Stage~\protect\circledblue{1}, we compare using the applicable baselines for each perturbation type against the perturbation-response prediction methods summarized in Table~\ref{tab:comparisonmethods} as well as two baselines found to outperform deep learning models: (1) linear baseline, and (2) perturbed mean \citep{ahlmann-eltzeDeeplearningbasedGenePerturbation2025}. In Stage~\protect\circledblue{2}, since existing methods do not provide a direct counterpart to our joint representation and cross-perturbation retrieval, we evaluate this stage with simple baselines: random retrieval and nearest neighbors.

\textbf{Data.} All K562 datasets were obtained through the \texttt{pertpy} package
\citep{heumosPertpyEndtoendFramework2026}. For genetic perturbations, we use the
K562 Replogle dataset \citep{replogleMappingInformationrichGenotypephenotype2022},
which contains 1,089 perturbations. For chemical perturbations, we use the K562
sci-Plex 3 dataset \citep{srivatsanMassivelyMultiplexChemical2020}, comprising
289 drugs. Genetic perturbations were preprocessed following the procedure used
in GEARS to retain strong perturbations. Across datasets, we restricted the
features to their common set and harmonized observations across perturbation
types. In the fused dataset, the total number of cells is $N = 432,448$. For further details on data preprocessing, we refer to Appendix ~\ref{app:extended-exp}.

\textbf{Stage~\protect\circledblue{1} results}. Table~\ref{tab:bck_k562_hvg: perpert} reports post-perturbation gene-expression prediction performance for chemical and genetic perturbations, using identical perturbation-level held-out splits and datasets across methods and tuned parameters of each method prior to training with multiple seeds. For further details on the hyperparameters, we refer to Appendix ~\ref{app:hparams}. Linear and baselines outperform all models in predicting post-treatment outcome expression \textit{{separate individual perturbation types} which has already been shown \citep{ahlmann-eltzeDeeplearningbasedGenePerturbation2025}. However, on the joint task, \CrispyDrug displays an added benefit in learning a representation predictive of post-treatment expression.}
Furthermore, in Appendix~\ref{app:extended-exp}, we show that the joint predictions of our \CrispyDrug are well-calibrated.

\textbf{Stage~\protect\circledblue{2} results: (i) Representation space.}
Figure~\ref{fig:pca} shows substantial overlap between genetic and chemical perturbations in the learned representation space. This indicates that balancing reduces perturbation-type-specific structure while preserving outcome-predictive representations (see Table~\ref{tab:bck_k562_hvg: perpert}). Overall, these results confirm the effectiveness of \CrispyDrug in learning a shared representation across perturbation types.

\textbf{Stage~\protect\circledblue{2} results: (ii) Perturbagen ~retrieval.}
Stage~\protect\circledblue{2} enables cross-retrieval between perturbation types.
Figure~\ref{fig:retrievalapproach2} shows drug-to-gene retrieval, where retrieved genes are retrieved given the representation of a drug. First, we define that cross-modal retrieval should retrieve \textbf{similar} perturbations across perturbation types. Therefore, to evaluate the effectiveness of the cross-modal retrieval \CrispyDrug, we follow the approach of analyzing retrieved perturbations to annotated target's pathway: \textit{are the genes retrieved belonging to the same pathway?} Furthermore, we compare the retrieval in \CrispyDrug against two baseline methods: random retrieval and nearest neighbors. To do so, we perform an over-representation analysis (ORA) on the genes retrieved by the either \CrispyDrug Stage 2 decoder or from baselines: random and nearest neighbors. Then, we compare the over-represented pathway(s) with the drug target's. Given the importance of gene ranks for ORA, random tends to have a very low agreement in the pathways over-represented vs target pathway, whereas, for \CrispyDrug stage 2 decoder, this demonstrates the importance of the \textit{k} (in this case 10) retrieved genes and their scores (Figure~\ref{fig:retrievalapproach2}).

\begin{figure}[!t]
    \vspace{-0.3cm}
    \centering
    \begin{minipage}[t]{0.48\textwidth}
        \vspace{0pt}
        \centering
        \includegraphics[width=0.5\linewidth]{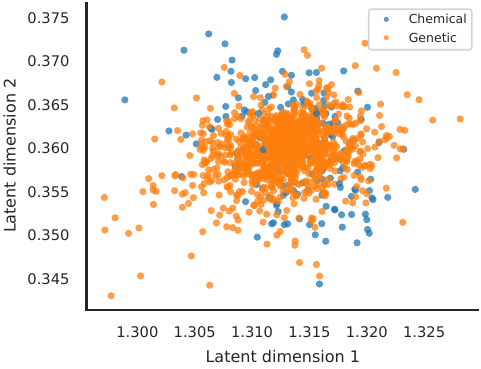}
        \vspace{-0.3cm}
        \caption{\textbf{Joint perturbation representations.}
        The latent dimensions of learned \CrispyDrug representations,
        which show substantial overlap between genetic and
        chemical perturbations.}
        \label{fig:pca}
    \end{minipage}
    \hfill
    \begin{minipage}[t]{0.5\textwidth}
        \vspace{0pt}
        \centering
        \includegraphics[width=\linewidth]{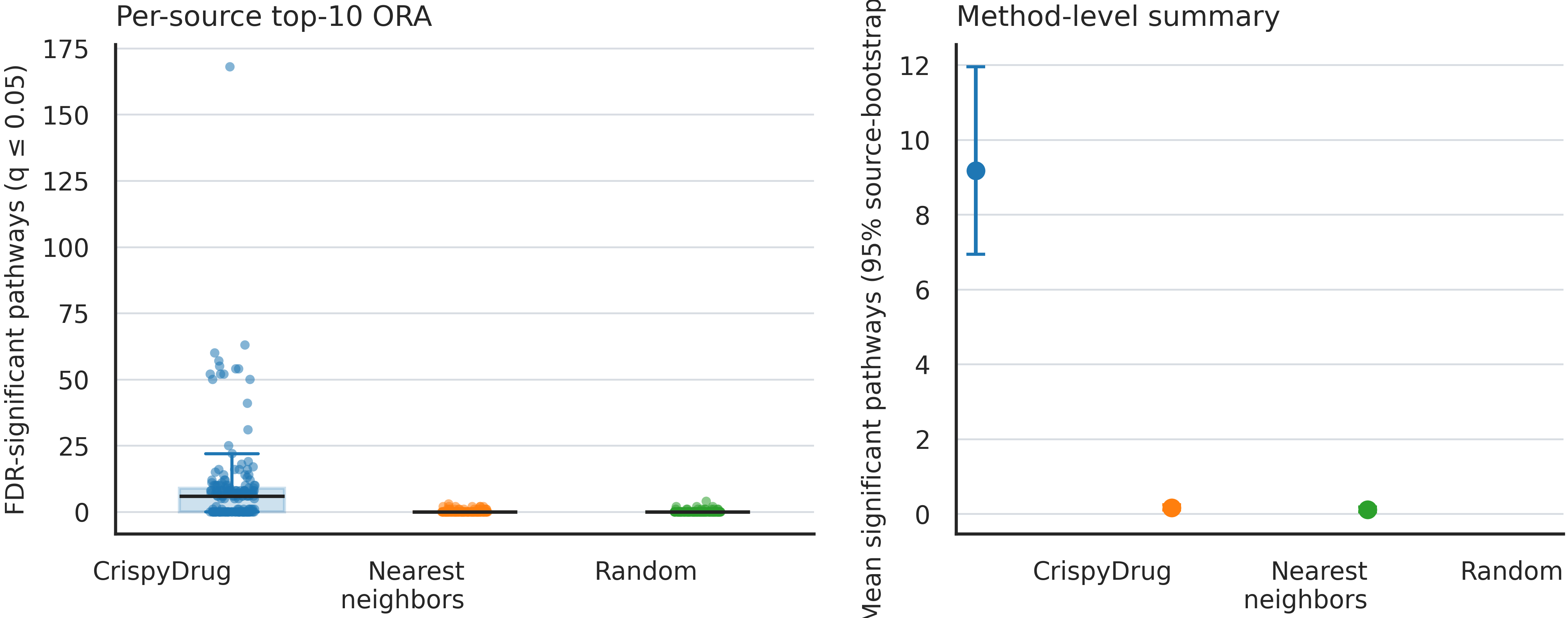}
        \vspace{-0.4cm}
        \caption{\textbf{Drug-to-gene cross-retrieval.}
        ORA on ranked genes vs the drug target's.}
        \label{fig:retrievalapproach2}
    \end{minipage}
    \vspace{-0.6cm}
\end{figure}

\vspace{-0.1cm}
\section{Outlook}
\vspace{-0.1cm}

\textbf{Randomization of fused data}. Our work rests on an important assumption. That is, in general, combining data from separate randomized experiments can only preserve a causal interpretation under a \emph{cross-study exchangeability assumption}: Namely, when {the experimental populations are comparable} and {potential outcomes are not systematically affected by study-specific factors}. Notably, the randomization within each experiment alone does not guarantee this property. Still, our work operates under this {cross-study exchangeability assumption}: It can be shown that our assumption of (iii)~\emph{the full randomization} is equivalent to both (iii-i)~\emph{within-study randomization} and (iii-ii)~\emph{cross-study exchangeability}. Hence, all the fused datasets in our work are treated \emph{as good as randomized}.  Importantly, if the required identification assumptions are violated, predictions of our \CrispyDrug no longer necessarily admit a causal interpretation, yet retain their predictive power.

\textbf{Cross-study heterogeneity and confounding.}
Importantly, in our \CrispyDrug, we \emph{do not aim to address unmeasured sources of cross-study heterogeneity or confounding} (e.g., differences in pre-treatment cellular states, culture conditions, or technical batch effects \citep{lueckenBenchmarkingAtlaslevelData2022}), and, hence, our method \emph{should not be interpreted as an explicit correction for such differences}.
Still, \CrispyDrug incorporates several measures that may reduce specific sources of nuisance variation.
Namely, control observations use a common perturbation embedding, providing a shared control input representation (given the same covariate input representation, i.e., the same cell line); the library-size loss can account for sequencing-depth variation.

\textbf{Interpretable mechanistic understanding.} We want to note the the term \emph{``causal''} generally encompasses several research directions that differ in their objectives and interpretations. For example, causal discovery aims to recover causal relationships among variables (e.g., gene regulatory networks), while causal effect estimation aims to determine how an outcome would change under an intervention \citep[e.g.,][]{rubin1974estimating,imbens2015causal,chernozhukov2026applied}. Our work follows the latter tradition of causal machine learning, where machine learning methods are used to estimate potential outcomes and treatment effects. Specifically, or \CrispyDrug models the effects of genetic and chemical interventions on post-treatment gene expression. We do not aim to recover gene regulatory graphs or identify the molecular mechanisms mediating these effects. Rather, we model the intervention-to-outcome relationship $(S,T)\rightarrow Y$ (conditional on $X$).

\textbf{Conclusion.} We introduced \CrispyDrug, a causal framework for learning joint representations of genetic and chemical perturbations through their effects on cellular state. Thus, allowing to create a shared latent space for associating perturbagens from chemical and genetic perturbation types.

\bibliography{bibliography}
\bibliographystyle{unsrtnat}

\appendix
\newpage
\section{Extended Related Work} \label{app:extended-rw}

\textbf{High-dimensional treatments in the potential outcomes framework.} From the point of view of the potential outcomes framework \citep{rubin1974estimating} (which we adopt in our work), comparatively little attention has been dedicated to the high-dimensional treatments setting. Some notable (and mostly recent) exceptions focus on time-varying treatment effect estimation \citep{robins2000marginal,hernan2001marginal}; off-policy learning \citep{schweisthal2023reliable}; treatment effects with structured treatments (e.g., graphs, images, text) \citep{harada2021graphite,kaddour2021causal,shi2026leveraging,imai2026leveraging,nakamura2026causal}; and high-dimensional instrumental variables \citep{tanimoto2021regret,schweisthal2025learning,lin2026learning}. We refer to \citet{kramer2026causal} for a more detailed overview of the topic and the formalization of the statistical complexity associated with learning high-dimensional treatment effects.  

\textbf{Static approaches to high-dimensionality.} Given this statistical complexity, existing approaches often impose simplifying structure on the treatment space \citep{kaddour2021causal,shi2026leveraging} or restrict it to predefined low-dimensional projections \citep{robins2000marginal,goplerud2025estimating}. We, on the other hand, follow a more flexible strategy and learn low-dimensional treatment representations directly from data; and, to the best of our knowledge, we are the first to formalize the causal interpretation of such representations \emph{specifically in the context of scRNA prediction}.

\textbf{Learnable representations of treatments.} Many works suggested a natural deep learning approach to the high-dimensionality of the treatments: learning low-dimensional representations \citep{sharma2020hi,zou2020counterfactual,harada2021graphite,tanimoto2021regret,parbhoo2021ncore,xu2024optimal,corcoll2026contrastive}. The application of deep learning also helps to enforce different constraints over the representations (independence from covariates \citep{harada2021graphite,tanimoto2021regret}, sparsity or structure of treatment interactions \citep{xu2024optimal}, and invariance to causally irrelevant treatment features \citep{corcoll2026contrastive}). In our work however, we apply a \emph{completely novel constraint}: We aim to balance the representations wrt. two treatment types with different structures (i.e., genetic and chemical perturbations), hence enforcing a joint structure of the representations.

\newpage
\section{CrispyDrug: Neural instantiation of the causal framework} \label{app:crispy}

\subsection{Algorithm}
In the following Algorithm~\ref{alg:crispydrug}, we describe our \CrispyDrug in detail.

\begin{algorithm}[htbp]
\caption{CrispyDrug}
\label{alg:crispydrug}
\begin{algorithmic}[1]

\Procedure{Stage1}{$\mathcal{D}$}
    \State Initialize $\operatorname{Enc}_g,\operatorname{Enc}_c,
    \operatorname{Enc}_X,\operatorname{Dec}_Y$
    \For{each minibatch $\mathcal{B}\subset\mathcal{D}$}
        \For{each $(X,S,A,D,Y)\in\mathcal{B}$}
            \If{$S=g$}
                \State $R\gets\operatorname{Enc}_g(A)+
                \operatorname{Enc}_{\mathrm{dose}}(D)$
            \Else
                \State $R\gets\operatorname{Enc}_c(A)+
                \operatorname{Enc}_{\mathrm{dose}}(D)$
            \EndIf
            \State $R_X\gets\operatorname{Enc}_X(X)$
            \State $(\hat{\mu},\hat{\theta},\hat{\pi},\hat{l})
            \gets\operatorname{Dec}_Y([R_X;R])$
            \State $\hat{Y}\gets(1-\hat{\pi})\odot\hat{\mu}$
        \EndFor
        \State $\mathcal{L}_{\text{total}}\gets
        \mathcal{L}_{\mathrm{ZINB}}(Y,\hat{\mu},\hat{\theta},\hat{\pi})
        +\gamma \, \mathcal{L}_{\text{nMSE}}(Y,\hat{Y}) +\omega \, \mathcal{L}_{\text{bal}}(\mathbbm{1}\{S = \mathrm{g} \}\cdot R, \mathbbm{1}\{S = \mathrm{c} \}\cdot R)
        $
        \State $\qquad 
        + \Omega \, \mathcal{L}_{\text{library}}(l,\hat{l})$
        \State Update $\operatorname{Enc}_g,\operatorname{Enc}_c,
        \operatorname{Enc}_X,\operatorname{Dec}_Y, \operatorname{Enc}_\text{dose}$ using $\nabla\mathcal{L}_{\text{total}}$
    \EndFor
    \State Freeze encoders and cache all representations $R$
\EndProcedure

\Procedure{Stage2}{$\{R_i,S_i,A_i,D_i\}$}
    \State Initialize $\operatorname{Dec}_g,\operatorname{Dec}_c,
    \operatorname{Dec}_{\mathrm{dose}}$
    \For{each minibatch}
        \For{each $(R,S,A,D)$}
            \If{$S=g$}
                \State $\hat{A}\gets\operatorname{Dec}_g(R)$
            \Else
                \State $\hat{A}\gets\operatorname{Dec}_c(R)$
            \EndIf
            \State $\hat{D}\gets\operatorname{Dec}_{\mathrm{dose}}(R)$
        \EndFor
        \State $\mathcal{L}_{\text{rec}}\gets
        \mathcal{L}_{\mathrm{pert}}(A,\hat{A})
        +\lambda_d\mathcal{L}_{\mathrm{dose}}(D,\hat{D})$
        \State Update $\operatorname{Dec}_g,\operatorname{Dec}_c,
        \operatorname{Dec}_{\mathrm{dose}}$ using $\nabla\mathcal{L}_{\text{rec}}$
    \EndFor
\EndProcedure

\State \Call{Stage1}{$\mathcal{D}$}
\State \Call{Stage2}{$\{R_i,S_i,A_i,D_i\}$}

\end{algorithmic}
\end{algorithm}

\subsection{Implementation of losses}

\subsubsection{Huber loss}
\label{app:loss-huber}
The \textbf{Huber loss} is as follows:
\begin{equation}
    \operatorname{HuberLoss}(y, \hat{y}) =
    \begin{cases}
    \frac{1}{2}(y-\hat{y})^2, & \text{if } |y-\hat{y}| \leq \delta, \\
    \delta\left(|y-\hat{y}|-\frac{1}{2}\delta\right), & \text{otherwise}.
    \end{cases}
    \label{eq:huber}
\end{equation}
In our experiments, we kept $\delta=1.0$.

We use the \textbf{Sinkhorn approximation of the Wasserstein distance} as our balancing loss, implemented
with \texttt{GeomLoss} \citep{feydy2019interpolating}. Let
$\hat{\alpha}$ and $\hat{\beta}$ denote the empirical distributions of
the genetic and chemical perturbation representations, respectively.
We compute
\begin{equation}
W^2\{\hat{\alpha},\hat{\beta}\}
=
\mathcal{S}_{\varepsilon}(\hat{\alpha},\hat{\beta})
=
\operatorname{OT}_{\varepsilon}(\hat{\alpha},\hat{\beta})
-\frac{1}{2}\operatorname{OT}_{\varepsilon}(\hat{\alpha},\hat{\alpha})
-\frac{1}{2}\operatorname{OT}_{\varepsilon}(\hat{\beta},\hat{\beta}),
\label{eq:wass}
\end{equation}
where $\operatorname{OT}_{\varepsilon}$ denotes entropy-regularized optimal
transport with regularization strength $\varepsilon$. In our case, GeomLoss
uses the ground cost $C(r,r')=\frac{1}{2}\lVert r-r'\rVert_2^2$. In our experiments, we kept $\varepsilon=0.5$.

We used the following weighting hyperparameters for the losses. In Stage~\protect\circledblue{1}, we set $\gamma = 0.5$ and $\Omega = 0.4$, and we vary $\omega \in(0.1, 0.3)$. In Stage~\protect\circledblue{2}, we set $\lambda_d = 1$.

\subsubsection{Zero-Inflated Binomial Distribution}
\label{app:loss-zinb}
\setlength{\parindent}{0pt}The \textbf{zero-inflated binomal distribution (ZINB)} is used to model count data exhibiting both overdispersion and an excess of zero observations. Its probability mass function (PMF) is defined as:
\begin{equation}
\label{eq:zinb_pmf}
P(y_i; \hat{\mu}_i, \hat{\theta}_i, \hat{z}_i)
=
\begin{cases}
\hat{z}_i + (1-\hat{z}_i)
\left(
\frac{\hat{\theta}_i}
{\hat{\theta}_i+\hat{\mu}_i}
\right)^{\hat{\theta}_i},
& \text{if } y_i = 0, \\[10pt]
(1-\hat{z}_i)
\frac{\Gamma(y_i+\hat{\theta}_i)}
{\Gamma(\hat{\theta}_i)\,\Gamma(y_i+1)}
\left(
\frac{\hat{\theta}_i}
{\hat{\theta}_i+\hat{\mu}_i}
\right)^{\hat{\theta}_i}
\left(
\frac{\hat{\mu}_i}
{\hat{\theta}_i+\hat{\mu}_i}
\right)^{y_i},
& \text{if } y_i > 0.
\end{cases}
\end{equation}

where $y_i$ denotes the observed count, $\hat{\mu}_i$ is the predicted mean, $\hat{\theta}_i$ is the predicted dispersion parameter, and $\hat{z}_i$ represents the predicted zero-inflation probability. Here, $\Gamma(\cdot)$ denotes the Gamma function.

\subsection{Other implementation details}

All models are trained with a batch size of 64 using the AdamW optimizer
\citep{loshchilovDecoupledWeightDecay2019}, with a learning rate of
$10^{-3}$ and a weight decay of $10^{-4}$. We apply early stopping with
a patience of 5 epochs. All experiments are run on a single NVIDIA A40 GPU.

\newpage
\section{Biological benchmark} \label{app:baselines}

\begin{table}[htbp]
\centering
\caption{\textbf{K562 datasets results}, mean $\pm$ standard error over 5 random seeds for all models after hyperparameter tuning. Reported: differential-expression consistency metrics: Cosine log fold change, cosine rank, DEG recall and weighted MSE. Results in the table are divided between those from drug models, genetic models and joint models based on the heldout set evaluated on and perturbation type(s) trained on.}

\label{tab:k562_hvg:de}
\small
\setlength{\tabcolsep}{5pt}
\renewcommand{\arraystretch}{1.15}
\begin{adjustbox}{max width=\textwidth}
\begin{tabular}{lccccc}
\toprule
\multicolumn{5}{l}{\textbf{K562 cell line:  2 datasets: 1 Chemical~\citep{srivatsanMassivelyMultiplexChemical2020}, 1 Genetic~\citep{replogleMappingInformationrichGenotypephenotype2022}}} \\
\midrule
\multicolumn{5}{l}{\textbf{Chemical models}} \\
\midrule
\textbf{Method} & Cosine logFC ($\uparrow$) & Cosine rank ($\uparrow$) & DE recall ($\uparrow$) & Weighted MSE($\downarrow$) \\
\midrule
Perturb Mean & \underline{0.7092 $\pm$ 0.0000} & 0.8408 $\pm$ 0.0000 & \textit{0.5250 $\pm$ 0.0000} & \underline{0.0030 $\pm$ 0.0000} \\
Linear & \textbf{0.7517 $\pm$ 0.0000} & \textit{0.8587 $\pm$ 0.0000} & \underline{0.5300 $\pm$ 0.0000} &  \textbf{0.0029 $\pm$ 0.0000} \\
Biolord & -0.2518 $\pm$ 0.0493 & 0.8056 $\pm$ 0.0095 & 0.3310 $\pm$ 0.0113 & \textit{0.0040 $\pm$ 0.0000} \\
ChemCPA & -0.7474 $\pm$ 0.0000 & \underline{0.8696 $\pm$ 0.0000} & 0.4500 $\pm$ 0.0000 &  0.0544 $\pm$ 0.0000 \\
PRnet & \textit{0.2416 $\pm$ 0.0014} & \textbf{0.8839 $\pm$ 0.0005} & \textbf{0.5504 $\pm$ 0.0032} & 0.0103 $\pm$ 0.0001 \\
CrispyDrug$_c$ & -0.5495 $\pm$ 0.0649 & 0.8372 $\pm$ 0.0028 & 0.4170 $\pm$ 0.0133 &  0.0047 $\pm$ 0.0002 \\
CrispyDrug & -0.6536 $\pm$ 0.0216 & 0.8435 $\pm$ 0.0042 & 0.4800 $\pm$ 0.0117 &  0.0069 $\pm$ 0.0004 \\
\midrule
\multicolumn{5}{l}{\textbf{Genetic models}} \\
\midrule
\textbf{Method} & Cosine logFC ($\uparrow$)& Cosine rank ($\uparrow$) & DE recall ($\uparrow$) & Weighted MSE ($\downarrow$)\\
\midrule
Perturb Mean & -0.4010 $\pm$ 0.0000 & 0.8879 $\pm$ 0.0000 & 0.4830 $\pm$ 0.0000 &  \textit{0.2088 $\pm$ 0.0000} \\
Linear & -0.6120 $\pm$ 0.0000 & 0.8858 $\pm$ 0.0000 & 0.4667 $\pm$ 0.0000 & \textbf{0.0709 $\pm$ 0.0000} \\
GEARS & 0.0548 $\pm$ 0.1114 & 0.8832 $\pm$ 0.0020 & 0.4382 $\pm$ 0.0035 & \underline{0.1853 $\pm$ 0.0256} \\
CPA & \underline{0.4460 $\pm$ 0.0000} & \textbf{0.9291 $\pm$ 0.0001} & \textbf{0.5928 $\pm$ 0.0005}  & 190.1336 $\pm$ 0.0181 \\
CrispyDrug$_g$ & \textit{0.2852 $\pm$ 0.1405} & \textit{0.9067 $\pm$ 0.0080} & \textit{0.5362 $\pm$ 0.0176} & 0.4124 $\pm$ 0.1055 \\
CrispyDrug & \textbf{0.4468 $\pm$ 0.0037} & \underline{0.9199 $\pm$ 0.0026} & \underline{0.5744 $\pm$ 0.0042} & 1.4325 $\pm$ 0.2985 \\
\midrule
\multicolumn{5}{l}{\textbf{Joint models}} \\
\midrule
\textbf{Method} & Cosine logFC ($\uparrow$)& Cosine rank ($\uparrow$) & DE recall ($\uparrow$)& Weighted MSE ($\downarrow$)\\
\midrule
Perturb Mean & \underline{0.3834 $\pm$ 0.0000} & \textbf{0.9089 $\pm$ 0.0000} & \underline{0.5050 $\pm$ 0.0000}  & \underline{82.6847 $\pm$ 0.0000} \\
Linear & \textbf{0.4345 $\pm$ 0.0000} & \textit{0.8749 $\pm$ 0.0000} & \textit{0.3580 $\pm$ 0.0000} &  \textit{108.2388 $\pm$ 0.0000} \\
CrispyDrug & \textit{0.2634 $\pm$ 0.0043} & \underline{0.9072 $\pm$ 0.0025} & \textbf{0.5587 $\pm$ 0.0030} & \textbf{1.1949 $\pm$ 0.2487} \\
\bottomrule
\end{tabular}
\end{adjustbox}
\end{table}


\newpage
\section{Hyperparameters} \label{app:hparams}

\setlength{\tabcolsep}{3pt}
\renewcommand{\arraystretch}{0.9}

\begin{longtable}{@{}
>{\raggedright\arraybackslash}p{0.13\linewidth}
>{\raggedright\arraybackslash}p{0.19\linewidth}
>{\raggedright\arraybackslash}p{0.48\linewidth}
>{\raggedright\arraybackslash}p{0.16\linewidth}
@{}}

\caption{Optimized hyperparameters.}
\label{tab:optimized-hyperparameters} \\

\toprule
\textbf{Method} &
\textbf{Parameter} &
\textbf{Search space} &
\textbf{Type} \\
\midrule
\endfirsthead

\toprule
\textbf{Method} &
\textbf{Parameter} &
\textbf{Search space} &
\textbf{Type} \\
\midrule
\endhead

\midrule
\multicolumn{4}{r}{\textit{Continued on next page}} \\
\endfoot

\bottomrule
\endlastfoot

PRnet & batch size & \{256, 512, 1024\} & choice \\
 & hidden layer sizes & \{64, 128, 256, 512\} & choice \\
 & adaptor layer sizes & \{64, 128, 256, 512\} & choice \\
 & z dimension & \{32, 64, 128\} & choice \\
 & comb dimension & \{32, 64, 128\} & choice \\
 & dropout rate & [0.0, 0.3] & uniform \\
 & learning rate & [1e-4, 3e-3] & log-uniform \\
 & weight decay & [1e-10, 1e-4] & log-uniform \\
 & scheduler factor & [0.1, 0.8] & uniform \\
 & scheduler patience & [3, 15] & integer \\
 & drug dimension & \{32, 64, 128, 256, 512, 1024\} & choice \\

\midrule

BioLOrd & n latent & \{64, 128, 256\} & choice \\
 & latent lr & [1e-5, 1e-3] & log-uniform \\
 & latent wd & [1e-8, 1e-3] & log-uniform \\
 & decoder lr & [1e-5, 1e-3] & log-uniform \\
 & decoder wd & [1e-8, 1e-3] & log-uniform \\
 & attribute nn lr & [1e-4, 1e-2] & log-uniform \\
 & attribute nn wd & [1e-8, 1e-3] & log-uniform \\
 & batch size & \{32, 64, 128\} & choice \\

\midrule

GEARS & hidden size & \{32, 64, 128\} & choice \\
 & num go gnn layers & [1, 3] & integer \\
 & num gene gnn layers & [1, 3] & integer \\
 & decoder hidden size & \{16, 32, 64\} & choice \\
 & direction lambda & [0.0, 1.0] & uniform \\
 & batch size & \{32, 64, 128\} & choice \\
 & lr & [1e-4, 3e-3] & log-uniform \\
 & weight decay & [1e-6, 1e-2] & log-uniform \\

\midrule

chemCPA & learning rate [1e-5, 1e-2] & log-uniform \\
 & autoencoder wd & [1e-8, 1e-5] & log-uniform \\
 & autoencoder width & \{64, 128, 256\} & choice \\
 & autoencoder depth & \{1, 3, 4\} & choice \\
 & adversary width & \{64, 128, 256\} & choice \\
 & adversary depth & \{1, 3, 4\} & choice \\
 & adversary lr & [1e-5, 1e-2] & log-uniform \\
 & adversary wd & [1e-8, 1e-4] & log-uniform \\
 & adversary steps & \{1, 2, 4\} & choice \\
 & reg adversary & [0.1, 30.0] & uniform \\
 & penalty adversary & [0.01, 10.0] & uniform \\
 & batch size & \{64, 128, 256\} & choice \\
 & dropout & [1e-1, 4e-1] & log \\
 & dosers lr & [1e-5, 1e-2] & log-uniform \\
 & dosers\_wd & [1e-8, 1e-4] & log-uniform \\

\midrule

graphVCI &latent dim & \{32, 64, 128, 256\} & choice \\
 & outcome\_emb dim & \{32, 64, 128, 256\} & choice \\
 & treatment emb dim & \{16, 32, 64, 128, 256\} & choice \\
 & covariate emb dim & \{16, 64, 128, 256\} & choice \\
 & encoder width & \{32, 64, 128, 256\} & choice \\
 & decoder\_width & \{16, 32, 64, 128, 256\} & choice \\
 & autoencoder lr & [3e-4, 1e-3] & log-uniform \\
 & discriminator lr & [3e-4, 1e-3] & log-uniform \\
 & autoencoder wd & [4e-7, 1e-4] & log-uniform \\
 & discriminator wd & [4e-7, 1e-4] & log-uniform \\
 & encoder depth & \{1, 2, 3\} & choice \\
 & decoder depth & \{1, 2, 3\} & choice \\
 & discriminator width & \{32, 64, 128\} & choice \\
 & discriminator depth & \{2, 4, 5\} & choice \\
 & discriminator steps & \{1, 3, 5\} & choice \\
 & step size lr & \{20, 45, 60\} & choice \\
 & batch size & \{32, 64, 128\} & choice \\

\midrule
CPA & n latent & \{32, 64, 128, 256\} & choice \\
 & doser type & \{logsigm\} & choice \\
 & n hidden encoder & \{128, 256, 512, 1024\} & choice \\
 & n layers encoder & \{1, 2, 3, 4, 5\} & choice \\
 & n hidden decoder & \{128, 256, 512, 1024\} & choice \\
 & n layers decoder & \{1, 2, 3, 4, 5\} & choice \\
 & use batch norm encoder & \{True, False\} & choice \\
 & use layer norm encoder & \{True, False\} & choice \\
 & use batch norm decoder & \{True, False\} & choice \\
 & use layer norm decoder & \{True, False\} & choice \\
 & dropout\_rate encoder & \{0.0, 0.1, 0.2, 0.25\} & choice \\
 & dropout\_rate decoder & \{0.0, 0.1, 0.2, 0.25\} & choice \\

\midrule

CrispyDrug: Stage 1 & learning rate & [1e-5, 1e-3] & log-uniform \\
 & weight decay & [1e-6, 1e-2] & log-uniform \\
 & hidden dim & \{16, 32, 64, 128\} & choice \\
 & dropout & [0.0, 0.5] & uniform \\
 & batch size & \{64, 128, 256\} & choice \\
 & representation dist. loss coefficient & [0.02, 1.0] & uniform \\
 & library loss weight & [0.1, 0.8] & uniform \\

\midrule

CrispyDrug: Stage 2 & phase 2 gene learning rate & [1e-5, 1e-3] & log-uniform \\
 & phase 2 drug learning rate & [1e-5, 1e-3] & log-uniform \\
 & phase 2 gene weight decay & [1e-6, 1e-2] & log-uniform \\
 & phase 2 drug weight decay & [1e-6, 1e-2] & log-uniform \\
 & phase 2 hidden dim & \{16, 32, 64, 128\} & choice \\
 & phase 2 dose weight & [0.0, 2.0] & uniform \\
 & batch size & \{32, 64, 128, 256\} & choice \\
 & drug decoder hidden dim & \{64, 128, 256, 512\} & choice \\
 & drug decoder depth & \{1, 2, 3, 4\} & choice \\
 & drug decoder dropout & [0.0, 0.3] & uniform \\
 & drug decoder minimum scale & \{0.0001, 0.001, 0.01\} & choice \\
 & drug decoder maximum scale & \{1.0, 5.0, 10.0\} & choice \\
 & gene decoder hidden dim & \{64, 128, 256, 512\} & choice \\
 & gene decoder depth & \{1, 2, 3, 4\} & choice \\
 & gene decoder dropout & [0.0, 0.3] & uniform \\
 & gene decoder minimum scale & \{0.0001, 0.001, 0.01\} & choice \\
 & gene decoder maximum scale & \{1.0, 5.0, 10.0\} & choice \\
\end{longtable}

\begin{table}[htbp]
\centering
\caption{Fixed hyperparameters.}
\label{tab:fixed-hyperparameters}
\setlength{\tabcolsep}{3pt}
\renewcommand{\arraystretch}{0.9}
\begin{tabular}{@{}p{0.14\linewidth}
p{0.20\linewidth}
>{\raggedright\arraybackslash}p{0.48\linewidth}
p{0.12\linewidth}@{}}
\toprule
\textbf{Method} &
\textbf{Parameter} &
\textbf{Search space} &
\textbf{Type} \\
\midrule
GEARS & num similar genes go graph & 20 & fixed \\
 & num similar genes co-express graph & 20 & fixed \\
 & coexpress threshold & 0.4 & fixed \\
\midrule
graphVCI & omega0 & 1.0 & fixed \\
 & omega1 & 50 & fixed \\
 & omega2 & 0.1 & fixed \\
 & encode aggr & 'sum' & fixed \\
 & decode aggr & 'dot' & fixed \\
 & graph mode & 'sparse' & fixed \\
 & outcome dist & 'normal' & fixed \\
 & dist mode & 'match' & fixed \\
 \bottomrule
\end{tabular}
\end{table}

\newpage
\section{Additional experiments} \label{app:extended-exp}

\subsection{Data preprocessing}

\textbf{Datasets.}
We distinguish between the two large datasets we use in our experiments: \textbf{K562 cell line dataset} and the \textbf{multi-cell line dataset}. 

\textbf{K562 cell line dataset.} 
This dataset contains single-cell data from genetically perturbed cells with 1089 perturbations \citep{replogleMappingInformationrichGenotypephenotype2022}, and chemically perturbed cells with 189 small molecules \citep{srivatsanMassivelyMultiplexChemical2020}. 

\textbf{The multi-cell line dataset.} 
This dataset pertains to 3 different cell lines: K562, A549 and MCF-7. Therefore, the dataset is fused using three large datasets \citep{replogleMappingInformationrichGenotypephenotype2022,srivatsanMassivelyMultiplexChemical2020,jiangSystematicReconstructionMolecular2025a} amounting to x cells, from the same parental cell lines perturbed with chemical and genetic perturbagens.

\textbf{Cellular covariates.}
Stage~\protect\circledblue{1} takes as input the cellular covariates $X$ together with the perturbation $T$. Because scRNA-seq is destructive, the pre-treatment expression profile of an individual perturbed cell cannot be observed. We therefore use the average RNA expression of unexposed cells from the corresponding parent cell line as a proxy for the pre-treatment covariates $X$. The output of Stage~\protect\circledblue{1} is the predicted post-perturbation gene-expression distribution $Y$ together with the learned perturbation representation $R_S(T)$.

\textbf{Genetic perturbation representation.}
For genetic perturbations, we use protein-based embeddings derived from the genes being perturbed. Specifically, we obtain the corresponding protein sequences and encode them using the pretrained evolutionary-scale protein language model ESM2 \citep{linEvolutionaryscalePredictionAtomiclevel2023}. This provides the genetic perturbagen embedding $A_g$ used by the genetic perturbation encoder.

\textbf{Chemical perturbation representation.}
For chemical perturbations, we represent the perturbagen directly based on the molecular structure using MolFormer embeddings \citep{rossLargescaleChemicalLanguage2022}. We deliberately avoid relying exclusively on annotated protein targets because compounds may act on multiple proteins or protein families, exhibit polypharmacology, and may lack complete target annotations. Molecular embeddings additionally allow the model to represent compounds for which such target information is unavailable.

\textbf{Heldout sets.} We have chosen identical sets as BioLord \citep{piranDisentanglementSinglecellData2024b} for chemical perturbations and CPA \citep{hetzelPredictingCellularResponses2022} for genetic perturbations see Table ~\ref{tab:oodsets}.
\begin{table}[h]
    \centering
    \caption{Heldout sets per perturbation type.}
    \label{tab:oodsets}
    \setlength{\tabcolsep}{2pt}
    \renewcommand{\arraystretch}{1.1}
    \scriptsize
    \begin{tabular}{@{}lccc@{}}
        \toprule
        Type & Source dataset & Perturbations \\
        \midrule
        Chemical  & \citep{srivatsanMassivelyMultiplexChemical2020}     & Dacinostat, Givinostat, Belinostat, Hesperadin, Quisinostat, Alvespimycin,Tanespimycin, TAK-901, Flavopiridol, Trametinib\\
        \midrule
        Genetic & \citep{replogleMappingInformationrichGenotypephenotype2022} & MRPL24, MMS22L, GTF2H1, CDC73, IPO9, RPL6, AARS, NUMA1, KANSL3, TCERG1\\
         \midrule
        Genetic & \citep{jiangSystematicReconstructionMolecular2025a} & TSC1,FOS,JUN,SMAD9,RELA,TRAFD1,PARP12,BRD9,UBA7,TRAF3,JUNB\\
\bottomrule
    \end{tabular}
\end{table}

\newpage
\subsection{Additional results}

\textbf{Stage~\protect\circledblue{1} results}. To further assess the quality of the joint predictions learned in
Stage~\protect\circledblue{1}, we compare predicted and observed gene-expression
values on the held-out perturbations in Figure~\ref{fig:joint-calibration}.
Predictions closely track the observed expression values, yielding an
$R^2$ of $0.841$ and a Pearson correlation of $0.918$. Although some large expression values tend to be underestimated, most predictions lie close to the identity line. This hints at the good predictive capabilities of our \CrispyDrug wrt. \emph{both perturbation types}.  

\begin{figure}[H]
    \vspace{-0.3cm}
    \centering
    \includegraphics[width=0.5\textwidth]{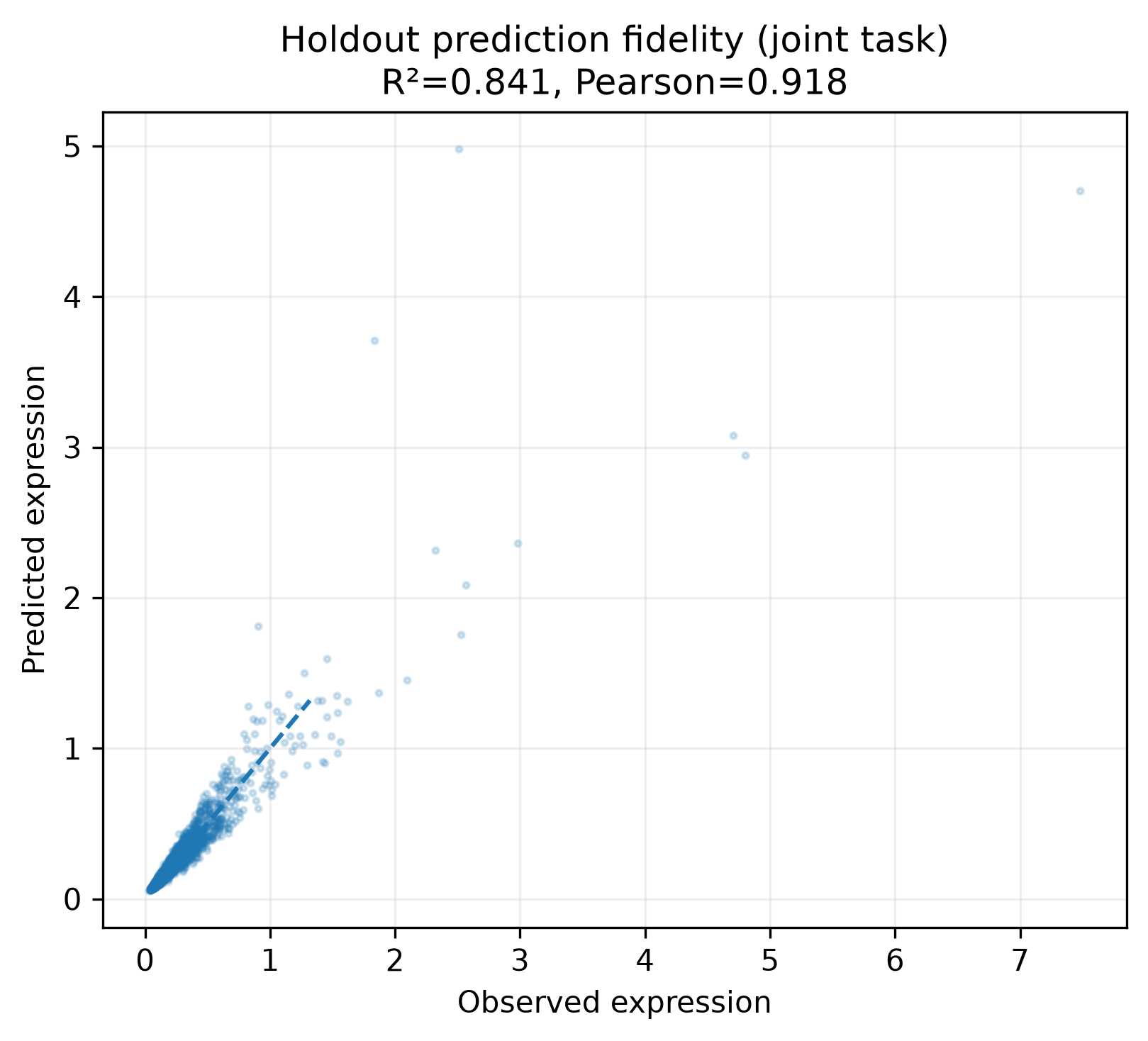}
    \vspace{-0.4cm}
    \caption{\textbf{Prediction fidelity on held-out perturbations.} Observed versus predicted gene-expression values for the joint \CrispyDrug model on the K562 cell line dataset. The dashed line denotes perfect agreement.}
    \label{fig:joint-calibration}
\end{figure}

\textbf{Ablation study}. To illustrate the effect of the balancing objective, Figure~\ref{fig:balancing-pca}
compares the learned representation spaces with $\omega=0$ and $\omega=0.25$.
Without balancing ($\omega=0$), genetic and chemical perturbations are almost
perfectly separated along the first principal component. In contrast, with
$\omega=0.25$, the two perturbation types substantially overlap, showing that the
balancing objective removes perturbation-type-specific separation and promotes a
shared representation space.

\begin{figure}[H]
    \vspace{-0.3cm}
    \centering
    \includegraphics[width=0.95\textwidth]{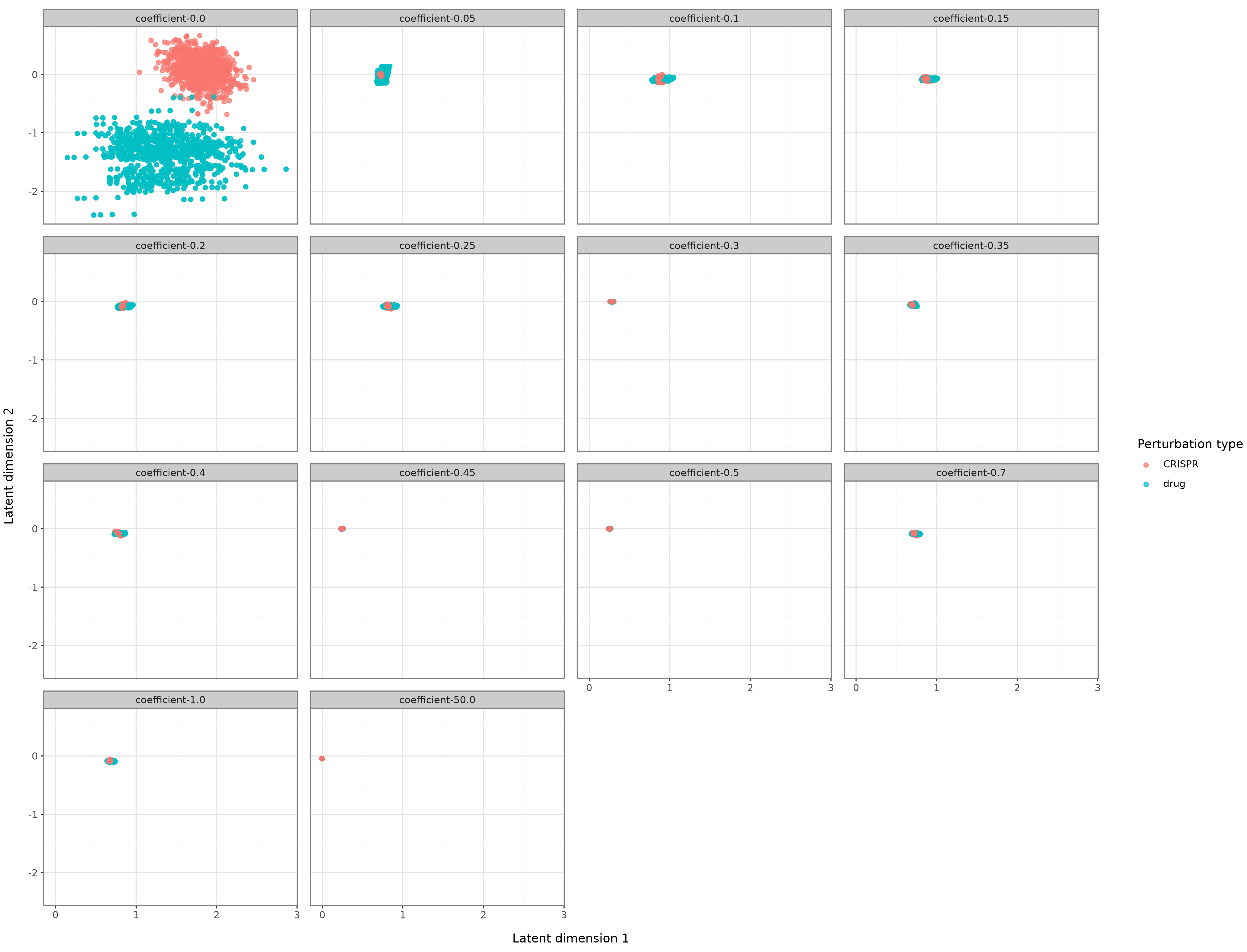}
    \vspace{-0.4cm}
    \caption{\textbf{Effect of the balancing weight on the learned representation space.}
    PCA projections of the learned perturbation representations on the K562 cell line dataset without balancing
    ($\omega=0$, left) and with balancing ($\omega=0.25$, right), colored by
    perturbation type.}
    \label{fig:balancing-pca}
\end{figure}

\textbf{Stage~\protect\circledblue{2} results: Balancing weight loss experiment}.
In order to assess the biological gain from varying the balancing weight loss, we compared a range of values of $\omega$ with respect to stage 2 metrics. We find that increasing the coefficient can best improve metrics when lying within a range of values (0.3-0.5) Figure~\ref{fig:balancinglossexp}.

\begin{figure}[th]
    \vspace{-0.1cm}
    \centering
    \includegraphics[width=\linewidth]{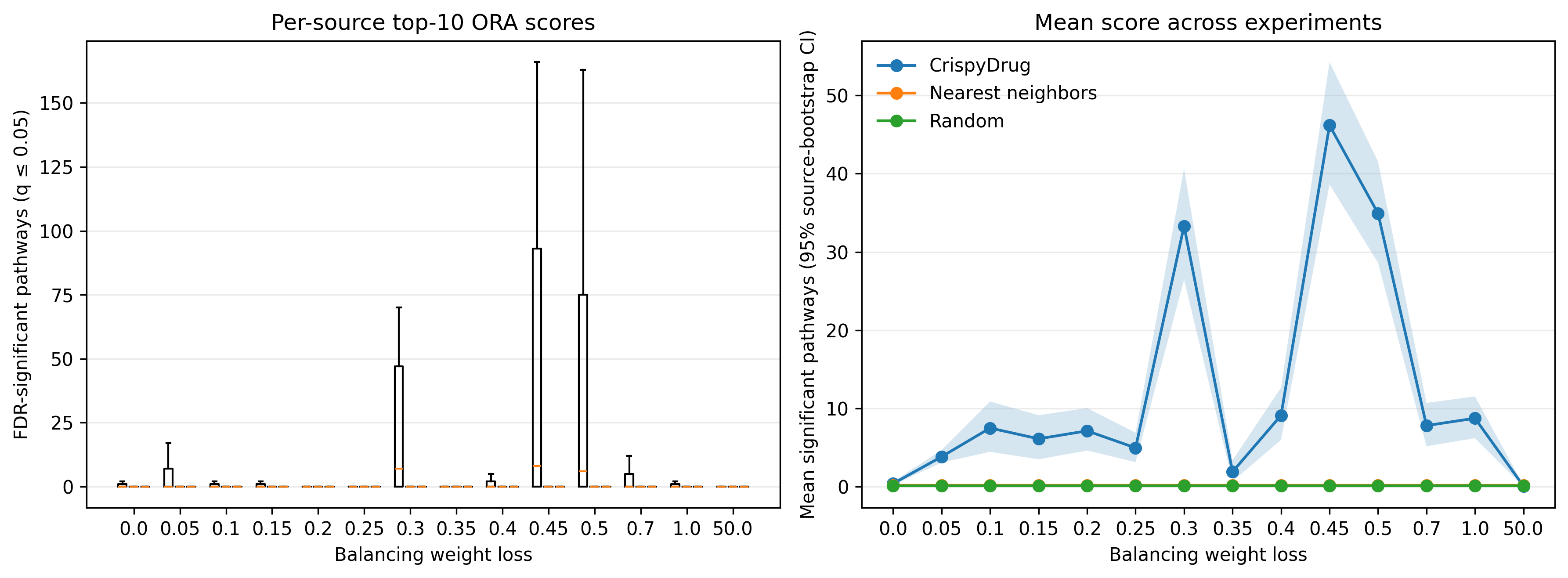}
    \vspace{-0.7cm}
    \caption{\textbf{Balancing weight loss experiment.} We compare stage 2 metric relating to pathway overlap of genes retrieved vs the target's.}
    \vspace{-0.4cm}
    \label{fig:balancinglossexp}
\end{figure}}

\begin{figure}[htbp]
    \centering
    \begin{subfigure}[b]{0.48\textwidth}
        \centering
        \includegraphics[width=\textwidth]{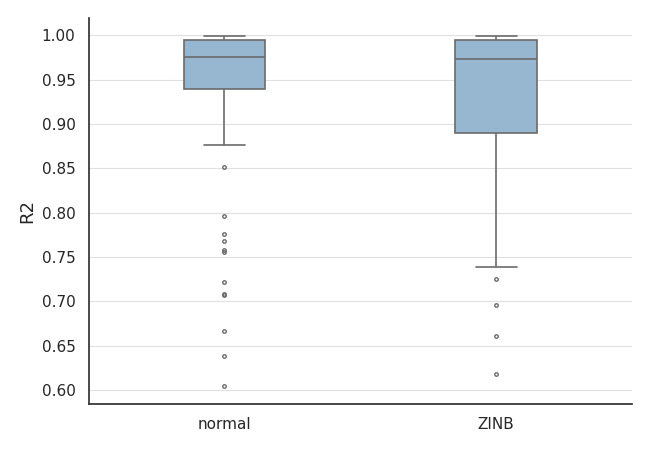}
        \caption{}
        \label{fig:subfig1}
    \end{subfigure}
    \hfill
    \begin{subfigure}[b]{0.48\textwidth}
        \centering
        \includegraphics[width=\textwidth]{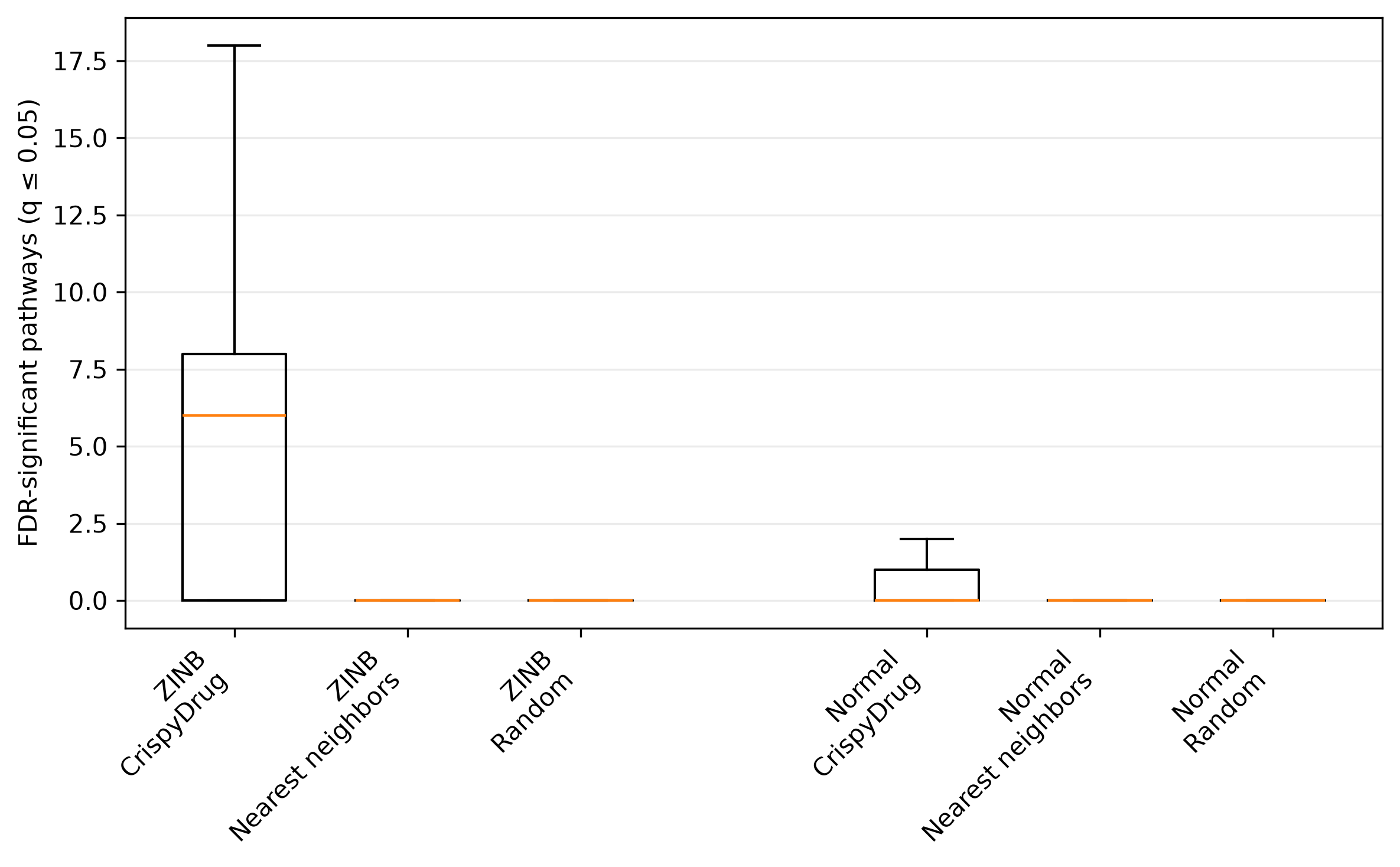}
        \caption{}
        \label{fig:subfig2}
    \end{subfigure}
    \caption{\textbf{Distribution objective experiment} We compare stage 1 and 2 metrics with respect to the objective distribution that the model is trained with.}
    \label{fig:stage2_zinbvnormal}
\end{figure}

\begin{figure}[th]
    \centering
    \includegraphics[width=0.56\linewidth]{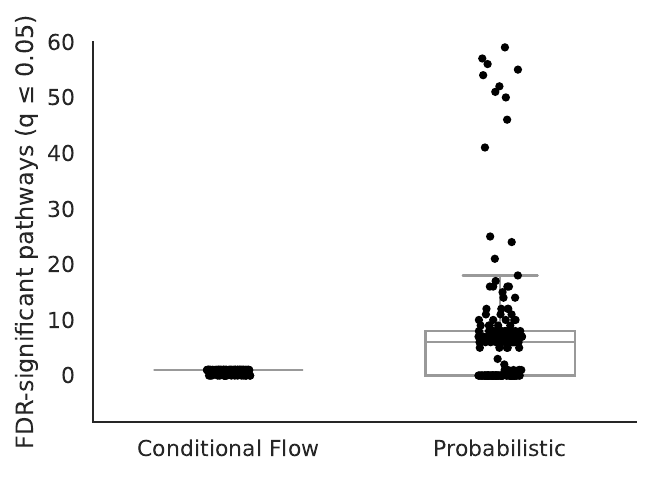}
    \caption{\textbf{Balancing weight loss experiment.} We compare stage 2 metric relating to pathway overlap of genes retrieved vs the target's.}
    \label{fig:decoderModelstage2}
\end{figure}

\textbf{Multi cell line results}. In order to demonstrate the general framework of CrispyDrug, we increased the dataset size specifically around the cell lines - adding more datasets of perturbations where the same cell line is involved \citep{jiangSystematicReconstructionMolecular2025a, srivatsanMassivelyMultiplexChemical2020, replogleMappingInformationrichGenotypephenotype2022}. To do so, we have also added the baseline expressions ($X$) of the respective cell lines. 

\begin{table}[htbp]
\centering
\caption{Multi cell line results, reported as mean $\pm$ standard error across seeds: Per-perturbation metrics.}
\label{tab:MulticellLine:perpert}
\small
\setlength{\tabcolsep}{5pt}
\renewcommand{\arraystretch}{1.15}
\begin{adjustbox}{max width=\textwidth}
\begin{tabular}{lccccc}
\toprule
\multicolumn{5}{l}{\textbf{K562, A549, MCF-7 cell lines (3 datasets): 1 Chemical~\citep{srivatsanMassivelyMultiplexChemical2020}, 2 Genetic~\citep{replogleMappingInformationrichGenotypephenotype2022, jiangSystematicReconstructionMolecular2025a}}} \\
\midrule
\multicolumn{6}{l}{\textbf{Chemical models}} \\
\midrule
\textbf{Method} & $\mathrm{MAE}$ ($\downarrow$) & $\mathrm{MSE}$($\downarrow$) & $R^2$ ($\uparrow$) & $r$ ($\uparrow$) & $\rho$ ($\uparrow$) \\
\midrule
Perturb Mean & \underline{0.0408 $\pm$ 0.0000} & \underline{0.0169 $\pm$ 0.0000} & \underline{0.9832 $\pm$ 0.0000} & \underline{0.9952 $\pm$ 0.0000} & \underline{0.9804 $\pm$ 0.0000}\\
Linear & \textbf{0.0387 $\pm$ 0.0000} & \textbf{0.0144 $\pm$ 0.0000} & \textbf{0.9855 $\pm$ 0.0000} & \textbf{0.9953 $\pm$ 0.0000} & \textbf{0.9820 $\pm$ 0.0000}\\
Biolord & 0.1395 $\pm$ 0.0004 & \textit{0.1599 $\pm$ 0.0030} & \textit{0.8357 $\pm$ 0.0029} & \textit{0.9180 $\pm$ 0.0016} & 0.8002 $\pm$ 0.0005  \\
ChemCPA & 0.2881 $\pm$ 0.0000 & 1.1803 $\pm$ 0.0000 & -0.0982 $\pm$ 0.0000 & -0.0020 $\pm$ 0.0000 & 0.0196 $\pm$ 0.0000 \\
PRnet & 0.1855 $\pm$ 0.0035 & 0.9455 $\pm$ 0.0339 & 0.0843 $\pm$ 0.0251 & 0.3602 $\pm$ 0.0499 & 0.7681 $\pm$ 0.0065  \\
CrispyDrug & \textit{0.0935 $\pm$ 0.0190} & 0.3026 $\pm$ 0.0768 & 0.6880 $\pm$ 0.1079 & 0.8792 $\pm$ 0.0723 & \textit{0.9009 $\pm$ 0.0408}\\
\midrule
\multicolumn{6}{l}{\textbf{Genetic models}} \\
\midrule
\textbf{Method} & $\mathrm{MAE}$ ($\downarrow$) & $\mathrm{MSE}$($\downarrow$) & $R^2$ ($\uparrow$) & $r$ ($\uparrow$) & $\rho$ ($\uparrow$) \\
\midrule
Perturb Mean & \textit{0.5017 $\pm$ 0.0000} & \textit{5.3083 $\pm$ 0.0000} & \textit{0.9755 $\pm$ 0.0000} & \textbf{0.9996 $\pm$ 0.0000} & \textit{0.9119 $\pm$ 0.0000}  \\
Linear & 0.9496 $\pm$ 0.0000 & 18.5405 $\pm$ 0.0000 & 0.9174 $\pm$ 0.0000 & 0.9990 $\pm$ 0.0000 & 0.8498 $\pm$ 0.0000  \\
GEARS & 1.2238 $\pm$ 0.0362 & 44.9513 $\pm$ 2.0618 & -11.9209 $\pm$ 0.9170 & 0.7176 $\pm$ 0.0090 & 0.6016 $\pm$ 0.0079\\
CPA & \textbf{0.1579 $\pm$ 0.0064} & \textbf{0.4145 $\pm$ 0.0940} & \textbf{0.9980 $\pm$ 0.0004} & \underline{0.9994 $\pm$ 0.0001} & \textbf{0.9775 $\pm$ 0.0005} \\
CrispyDrug & \underline{0.2800 $\pm$ 0.0573} & \underline{1.9646 $\pm$ 1.0020} & \underline{0.9905 $\pm$ 0.0048} & \textit{0.9991 $\pm$ 0.0001} & \underline{0.9707 $\pm$ 0.0057}  \\
\midrule
\multicolumn{6}{l}{\textbf{joint models}} \\
\midrule
\textbf{Method} & $\mathrm{MAE}$ ($\downarrow$) & $\mathrm{MSE}$($\downarrow$) & $R^2$ ($\uparrow$) & $r$ ($\uparrow$) & $\rho$ ($\uparrow$) \\
\midrule
Perturb Mean & \underline{1.4640 $\pm$ 0.0000} & \underline{49.5144 $\pm$ 0.0000} & \textit{-10.5904 $\pm$ 0.0000} & \underline{0.8378 $\pm$ 0.0000} & \underline{0.7615 $\pm$ 0.0000}\\
Linear & \textit{1.8259 $\pm$ 0.0000} & \textit{101.6376 $\pm$ 0.0000} & \underline{-1.9405 $\pm$ 0.0000} & \textit{0.6883 $\pm$ 0.0000} & \textit{0.6237 $\pm$ 0.0000}\\
CrispyDrug & \textbf{0.2100 $\pm$ 0.0428} & \textbf{1.3414 $\pm$ 0.6544} & \textbf{0.8771 $\pm$ 0.0435} & \textbf{0.9541 $\pm$ 0.0272} & \textbf{0.9445 $\pm$ 0.0189} \\
\bottomrule
\end{tabular}
\end{adjustbox}
\end{table}

\begin{table}[htbp]
\centering
\caption{Multi cell line results, reported as mean $\pm$ standard error across seeds: DE-subset and differential-expression consistency metrics.}
\label{tab:MulticellLine:de}
\small
\setlength{\tabcolsep}{5pt}
\renewcommand{\arraystretch}{1.15}
\begin{adjustbox}{max width=\textwidth}
\begin{tabular}{lccc}
\toprule
\multicolumn{4}{l}{\textbf{K562, A549, MCF-7 cell lines (3 datasets): 1 Chemical~\citep{srivatsanMassivelyMultiplexChemical2020}, 2 Genetic~\citep{replogleMappingInformationrichGenotypephenotype2022, jiangSystematicReconstructionMolecular2025a}}} \\
\midrule
\multicolumn{4}{l}{\textbf{Chemical models}} \\
\midrule
\textbf{Method} & Cosine rank ($\uparrow$) & DEG recall ($\uparrow$) & Weighted MSE ($\downarrow$) \\
\midrule
Perturb Mean & \underline{0.9070 $\pm$ 0.0000} & 0.5550 $\pm$ 0.0000 & \underline{0.0176 $\pm$ 0.0000} \\
Linear & \textit{0.9067 $\pm$ 0.0000} & \textit{0.5700 $\pm$ 0.0000} & \textbf{0.0159 $\pm$ 0.0000} \\
Biolord & 0.8568 $\pm$ 0.0016 & 0.5030 $\pm$ 0.0020 & \textit{0.1417 $\pm$ 0.0009} \\
ChemCPA & \textbf{0.9154 $\pm$ 0.0000} & \textbf{0.6100 $\pm$ 0.0000} & 0.5216 $\pm$ 0.0000 \\
PRnet & 0.9011 $\pm$ 0.0015 & \underline{0.6030 $\pm$ 0.0198} & 0.3375 $\pm$ 0.0271 \\
CrispyDrug & 0.8767 $\pm$ 0.0041 & 0.5210 $\pm$ 0.0270 & 0.1419 $\pm$ 0.0747 \\
\midrule
\multicolumn{4}{l}{\textbf{Genetic models}} \\
\midrule
\textbf{Method} & Cosine rank ($\uparrow$) & DEG recall ($\uparrow$) & Weighted MSE ($\downarrow$) \\
\midrule
Perturb Mean & \underline{0.9903 $\pm$ 0.0000} & \textbf{0.9550 $\pm$ 0.0000} & \underline{10.7684 $\pm$ 0.0000} \\
Linear & \textit{0.9790 $\pm$ 0.0000} & 0.9333 $\pm$ 0.0000 & 37.7063 $\pm$ 0.0000 \\
CPA & 0.9780 $\pm$ 0.0015 & \underline{0.9530 $\pm$ 0.0048} & \textbf{0.5469 $\pm$ 0.1523} \\
GEARS & 0.9644 $\pm$ 0.0029 & 0.8386 $\pm$ 0.0172 & 628.2247 $\pm$ 21.5571 \\
CrispyDrug & \textbf{0.9904 $\pm$ 0.0002} & \textit{0.9506 $\pm$ 0.0031} & \textit{24.1113 $\pm$ 5.8128} \\
\midrule
\multicolumn{4}{l}{\textbf{Joint models}} \\
\midrule
\textbf{Method} & Cosine rank ($\uparrow$) & DEG recall ($\uparrow$) & Weighted MSE ($\downarrow$) \\
\midrule
Perturb Mean & \textbf{0.9681 $\pm$ 0.0000} & \underline{0.7850 $\pm$ 0.0000} & \underline{105.7495 $\pm$ 0.0000} \\
Linear & \textit{0.9371 $\pm$ 0.0000} & \textit{0.5780 $\pm$ 0.0000} & \textit{171.1724 $\pm$ 0.0000} \\
CrispyDrug & \underline{0.9477 $\pm$ 0.0016} & \textbf{0.7895 $\pm$ 0.0085} & \textbf{15.1228 $\pm$ 3.6607} \\
\bottomrule
\end{tabular}
\end{adjustbox}
\end{table}

\end{document}